%% file: main.tex
\RequirePackage{scrlfile}
\PreventPackageFromLoading{CJKutf8}
\PassOptionsToPackage{sort&compress}{natbib}
\documentclass[11pt,a4paper]{jitagent}

\makeatletter\@ifundefined{openbox}{}{}\makeatother
\usepackage{amsthm}
\usepackage{algorithm}
\usepackage{algpseudocode}
\usepackage{multirow}
\usepackage{colortbl}
\usepackage[noabbrev,nameinlink,capitalize]{cleveref}
\usepackage{atria-jit-branding}
\crefname{equation}{Eq.}{Eqs.}
\Crefname{equation}{Eq.}{Eqs.}

\definecolor{atria}{HTML}{2456A6}
\definecolor{atrialight}{HTML}{E9EEF7}
\definecolor{atriablue}{HTML}{2F5E9E}
\hypersetup{
  colorlinks=true,
  linkcolor=atria,
  citecolor=atriablue,
  urlcolor=atriablue,
  pdftitle={What Drives On-Policy Self-Distillation? From Privileged Information to Epistemic Contrast},
  pdfauthor={Yongkang Yang, Zhezheng Hao, Jiarui Yu, Hong Wang, Lixin Liu, Qiang Lin, Xiaoyun Liang, and Hande Dong}
}

\newcommand{\method}{EpiC}
\newcommand{\kl}{D_{\mathrm{KL}}}
\newcommand{\E}{\mathbb{E}}
\newcommand{\rowhl}{\rowcolor{atrialight}}

\newtheorem{proposition}{Proposition}

\newtheorem{corollary}{Corollary}

\definecolor{cardbg}{HTML}{E9EEF7}
\definecolor{cardline}{HTML}{D3DDEE}
\definecolor{inkdark}{HTML}{141B26}
\definecolor{inkmuted}{HTML}{506075}
\newcommand{\amark}[1]{\textsuperscript{\mdseries\fontsize{7pt}{7pt}\selectfont #1}}
\newtcolorbox{titlecard}{%
  enhanced, width=\textwidth,
  colback=cardbg, colframe=cardline, boxrule=0.45pt, arc=7pt,
  left=0.75cm, right=0.75cm, top=0.40cm, bottom=0.38cm,
  before skip=0pt, after skip=0.65em
}

\title{What Drives On-Policy Self-Distillation?\\
  From Privileged Information to Epistemic Contrast}
\author{Yongkang Yang et al.}

\begin{document}

\vspace*{-1.40cm}
\begin{titlecard}
\begingroup
\setlength{\parskip}{0pt}%
{\fontsize{20.5pt}{24pt}\selectfont\bfseries\color{inkdark}
 What Drives On-Policy Self-Distillation?\par}
\vspace{4pt}
{\fontsize{12.8pt}{15.6pt}\selectfont\color{inkmuted}
 From Privileged Information to Epistemic Contrast\par}
\vspace{8.5pt}
{\fontsize{10.1pt}{13.2pt}\selectfont\bfseries\color{inkdark}
 Yongkang~Yang\amark{1*},\hspace{0.28em} Zhezheng~Hao\amark{2*},\hspace{0.28em}
 Jiarui~Yu\amark{1},\hspace{0.28em} Hong~Wang\amark{1},\\
 Lixin~Liu\amark{3},\hspace{0.28em} Qiang~Lin\amark{1},\hspace{0.28em}
 Xiaoyun~Liang\amark{1\textdagger},\hspace{0.28em} Hande~Dong\amark{1\textdagger}\par}
\vspace{3.5pt}
{\fontsize{9.2pt}{11.5pt}\selectfont\color{inkmuted}
 \amark{1}Tencent, WorkBuddy Team\hspace{1.2em}%
 \amark{2}Zhejiang University\hspace{1.2em}%
 \amark{3}Tsinghua University\par}
\vspace{5pt}
{\fontsize{8.5pt}{11.2pt}\selectfont\color{inkmuted}
 \textsuperscript{*}Equal contribution.\hspace{0.9em}%
 \textsuperscript{\textdagger}Corresponding authors.\par}
\vspace{2.5pt}
{\fontsize{8.5pt}{11.2pt}\selectfont
 \textbf{\color{inkdark}Code:}\hspace{0.35em}\href{https://github.com/lauvlalala/EpiC}{\texttt{\color{atriablue}github.com/lauvlalala/EpiC}}\hspace{0.95em}%
 \textbf{\color{inkdark}Emails:}\hspace{0.35em}\href{mailto:eoncanyang@tencent.com}{\texttt{\color{atriablue}eoncanyang@tencent.com}}, \href{mailto:donghd66@gmail.com}{\texttt{\color{atriablue}donghd66@gmail.com}}\par}
\vspace{8pt}
{\fontsize{9.95pt}{14.0pt}\selectfont\color{inkdark}
\setlength{\parskip}{3pt}%
\textbf{\color{atria}Abstract.}\hspace{0.45em}%
On-Policy Self-Distillation (OPSD) offers an appealing approach to improving the reasoning capabilities of large language models by leveraging privileged context, such as reference solutions or environment feedback.
However, recent studies show that such context does not reliably improve reasoning and can even degrade performance.
To understand the underlying mechanism of OPSD, we systematically examine how different forms of privileged context affect training performance.
Intriguingly, we uncover the \textbf{Epistemic Contrast Law}: the difference in the level of reflection between teacher and student, measured before training, strongly predicts the student's performance after training.
This shows that reflection contrast, rather than solution content, governs the effectiveness of OPSD, while single-context distillation remains capped by the teacher.
Building on this, we propose \textbf{Epistemic Contrastive Self-Distillation (\method{})}, which contrasts a frozen model under deliberative and direct contexts to form a static target without reference solutions or verifiers.
Within a unified optimization framework, we theoretically show that \method{} preserves strict convexity with a unique optimum beyond a single teacher, and that its closed-form target avoids iterative repulsive drift.
Across 14 configurations spanning six models, three families, and four regimes, \method{} consistently improves over base models and outperforms standard OPSD, surpassing native thinking baselines on competition math in cross-mode distillation while generalizing across reasoning domains.
\par}
\endgroup
\end{titlecard}
\begin{figure}[H]
  \centering
  \includegraphics[width=\linewidth]{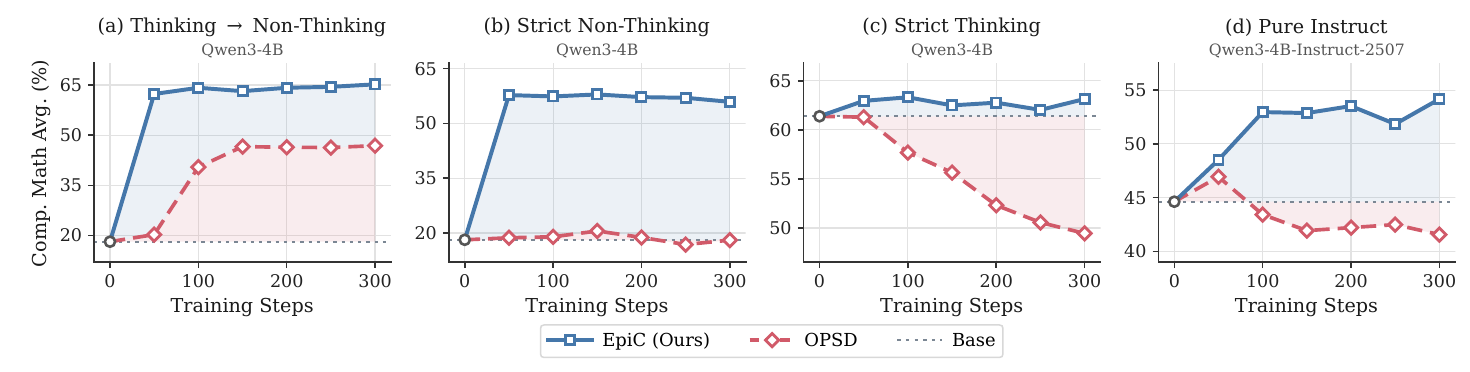}
  \caption{Training dynamics across four self-distillation settings on Qwen3-4B and Qwen3-4B-Instruct-2507.}
  \label{fig:dynamics}
\end{figure}

\input{sections/01_intro}
\input{sections/02_prelim}
\input{sections/02_diagnosis}

\input{sections/03_method}
\input{sections/04_theory}

\input{sections/05_experiments}
\input{sections/06_related}
\input{sections/07_conclusion}

\bibliographystyle{plainnat}
\bibliography{references}

\clearpage
\appendix

\begingroup
\titlespacing*{\section}{0pt}{2.0ex plus 0.5ex minus 0.3ex}{0.6ex}
\titlespacing*{\subsection}{0pt}{1.7ex plus 0.4ex minus 0.2ex}{0.45ex}
\setlength{\intextsep}{8pt plus 2pt minus 2pt}
\setlength{\textfloatsep}{10pt plus 2pt minus 2pt}
\setlength{\floatsep}{8pt plus 2pt minus 2pt}
\renewcommand{\topfraction}{0.92}
\renewcommand{\bottomfraction}{0.85}
\renewcommand{\textfraction}{0.05}
\renewcommand{\floatpagefraction}{0.85}

\vspace*{-0.6em}
\begin{center}
  {\fontsize{16pt}{20pt}\selectfont\bfseries\color{atria}Appendix}
\end{center}
\vspace{-0.2em}

\crefalias{section}{appendix}
\crefalias{subsection}{appendix}
\input{sections/appendix}
\endgroup

\end{document}

%% file: sections/01_intro.tex
\section{Introduction}
\label{sec:intro}

Improving the reasoning capabilities of large language models often relies on knowledge distillation \citep{gu2024minillm,agarwal2024gkd} or reinforcement learning with verifiable rewards \citep{shao2024deepseekmath,deepseekai2025r1}.
However, the former relies on a stronger external teacher, while the latter relies on carefully crafted verifiers.
On-Policy Self-Distillation (OPSD) offers an appealing alternative requiring neither a stronger teacher nor a reward model \citep{zhao2026opsd,shenfeld2026sdft,hubotter2026sdpo}.
In OPSD, the same model serves as both student and teacher: the student samples rollouts from the problem alone, while a frozen copy acting as the teacher receives privileged context---typically a reference solution or environment feedback.
The student then minimizes token-level KL divergence to match the teacher's next-token distributions at every prefix along its trajectory~\citep{zhao2026opsd}.

Despite its appeal, OPSD does not consistently improve reasoning performance across settings \citep{shen2026purified,qiu2026audit}, and long-horizon training can become unstable (\cref{fig:dynamics}).
Recent studies further show that using reference solutions as privileged context may fail to provide reliable token-level guidance and even degrade reasoning \citep{qiu2026audit}; conversely, even task-irrelevant privileged contexts---such as shuffled solutions from other problems or incorrect solutions---can still yield substantial gains \citep{zheng2026shuffled,hao2026learning}, and reducing solution-induced shortcuts improves performance \citep{shen2026purified}.
These observations challenge the natural explanation that privileged teachers transfer problem-solving knowledge to students.
Therefore, a natural yet fundamental question arises: \emph{if privileged teachers are not simply transferring solution knowledge, what property of the privileged context governs the effectiveness of OPSD?}

To answer this question, we systematically compare eight OPSD teacher-context conditions together with the untrained student baseline.
We find that what governs the effectiveness of OPSD is not the content of a reference solution, but the \textbf{epistemic contrast} between teacher and student---the difference in the level of reflection between teacher and student.
We quantify this initial contrast via the difference in reflection-marker density between teacher and student responses.
Across all nine conditions, a linear regression of performance after training on this epistemic contrast before training explains over 97\% of the variance at every tested scale ($R^2 = 0.995$ on Qwen3-1.7B, $0.992$ on 4B, and $0.971$ on 8B), a regularity we call the \textbf{Epistemic Contrast Law}.
This law makes distillation gains predictable before training and explains why reference solutions can weaken OPSD: exposing the answer induces hindsight shortcuts that suppress teacher reflection and shrink the contrast.
At the same time, even the best solution-free single teacher only matches the model's native thinking baseline, revealing an imitation ceiling inherent to single-context OPSD.

To widen epistemic contrast and surpass this single-teacher ceiling without reference solutions, we introduce \textbf{Epistemic Contrastive Self-Distillation (\method{})}.
Specifically, \method{} keeps the trainable student in its clean target mode and evaluates a frozen copy of the base model under two opposing contexts: a deliberative context that encourages reflection and a direct context that encourages an immediate answer.
Contrasting their token-level predictions favors reflective continuations over direct ones.
Regularizing this contrast toward the deliberative distribution yields a closed-form static target, which the student matches along its own rollouts via forward KL divergence.
Theoretically, we compare \method{} with existing self-distillation objectives within a unified two-KL optimization framework.
We prove that \method{} lies in the only regime that preserves strict convexity and moves the unique optimum beyond a single teacher.
Within this regime, we characterize how the contrast strength $\alpha$ governs the trade-off between contrast gain and KL distortion.
Finally, an analysis of iterative repulsive updates shows that this closed-form target reaches the corresponding fixed point in a single step; \method{} thus decouples contrast strength from stability and avoids training collapse.

We evaluate \method{} on six models across three families (Qwen3, SmolLM3, and Olmo-3; 1.7B--8B) covering all four self-distillation settings---cross-mode (\texttt{T$\to$NT}), strict non-thinking (\texttt{NT$\to$NT}), strict thinking (\texttt{T$\to$T}), and pure instruction-tuned (\texttt{Instruct})---for 14 configurations in total, using one shared set of default hyperparameters.
On competition mathematics, \method{} improves over the base model in all 14 configurations, surpasses every hybrid model's native thinking baseline in cross-mode distillation without thinking tags, and consistently outperforms supervised GRPO, standard OPSD, and recent self-distillation variants such as Purified OPSD and DAPD.
Although trained solely on solution-free math prompts, \method{} also improves consistently across all 14 configurations on out-of-domain science (SciBench), logic (LogiQA 2.0), and coding (LiveCodeBench v6) benchmarks.

%% file: sections/02_prelim.tex
\section{Preliminaries}
\label{sec:prelim}

Let $x \sim \mathcal{D}$ denote a task and $y = (y_1, \dots, y_{|y|})$ a response over a finite vocabulary $\mathcal{V}$, with $y_{<t} = (y_1, \dots, y_{t-1})$ denoting the prefix preceding index $t$.
We consider a frozen base language model $\pi_0$ and a trainable student policy $\pi_\theta$ initialized from $\pi_0$, both defining autoregressive next-token distributions over $\mathcal{V}$.
Given a task $x$, the student generates an on-policy rollout $y \sim \pi_\theta(\cdot \mid x)$ conditioned solely on $x$, forming the autoregressive prefix $(x, y_{<t})$ and next-token distribution $\pi_\theta(\cdot \mid x, y_{<t})$ at each decoding step $t$.

In OPSD \citep{zhao2026opsd,shenfeld2026sdft,hubotter2026sdpo}, the frozen model $\pi_0$ acts as a teacher by conditioning additionally on a privileged context $c$---such as a reference solution, a reasoning-mode template, or a short assistant prefix---to produce target next-token distributions $\pi_0(\cdot \mid x, y_{<t}, c)$ at every prefix $(x, y_{<t})$ visited by the student.
The student $\pi_\theta$ is trained to match these teacher distributions on its own rollouts by minimizing the token-level forward KL divergence:
\begin{equation}
  \mathcal{L}_{\mathrm{OPSD}}(\theta; c)
  = \E_{x \sim \mathcal{D},\; y \sim \pi_{\mathrm{sg}(\theta)}(\cdot \mid x)}
  \left[
    \sum_{t=1}^{|y|}
    \kl\!\left(\pi_0(\cdot \mid x, y_{<t}, c) \,\|\, \pi_\theta(\cdot \mid x, y_{<t})\right)
  \right],
  \label{eq:exact_opsd}
\end{equation}
where $\mathrm{sg}(\cdot)$ denotes the stop-gradient operator, and the privileged context $c$ is used only during training and omitted at inference time.

Practical OPSD implementations often clip per-token KL terms at a fixed threshold, which can reverse gradients on high-divergence tokens and introduce student-dependent drift \citep{huang2026clipping,he2026tra}.
Following \citet{huang2026clipping} and \citet{he2026tra}, we use the exact unclipped forward KL objective in \cref{eq:exact_opsd} throughout this work, which is strictly convex in the student next-token distribution at each prefix and attains its unique minimum at $\pi_\theta^*(\cdot \mid x, y_{<t}) = \pi_0(\cdot \mid x, y_{<t}, c)$.

%% file: sections/02_diagnosis.tex
\section{What Actually Drives OPSD? An Empirical Study}
\label{sec:diagnosis}

Under the standard knowledge-transfer view of OPSD, conditioning the teacher on more accurate solution information should consistently strengthen token-level supervision.
Yet existing evidence conflicts with this prediction across settings: reference-conditioned teachers can induce thinking collapse in long-chain-of-thought models by suppressing backtracking and self-verification~\citep{green2026automatisation,shen2026purified}, degrade accuracy across reasoning modes~\citep{qiu2026audit,kaur2026rethinking}, and perform no better than shuffled or task-irrelevant contexts~\citep{zheng2026shuffled,hao2026learning,ichihara2026dissecting}.
Because prior studies vary base models, training objectives, and context templates simultaneously, it remains unclear which property of the privileged context actually governs OPSD outcomes.
To isolate this mechanism, we first formalize the behavioral difference induced by teacher conditioning, and then conduct a controlled study that holds the student and optimization fixed while systematically varying only the privileged context.

\subsection{Epistemic Contrast}
\label{sec:epistemic_contrast}

Since solution content does not explain OPSD gains, we look instead to how the privileged context alters the teacher's reasoning behavior.
Recent failure modes in OPSD often manifest as a decline or loss of reflective ability in the trained model~\citep{green2026automatisation,shen2026purified}.
Since the objective in \cref{eq:exact_opsd} depends on the \emph{relative} gap between teacher and student, this motivates measuring how differences in their reflective patterns affect OPSD training.
Inspired by Dewey's view of reflection as inquiry under uncertainty~\citep{dewey1910how}, we formalize this gap as \textbf{epistemic contrast}, which characterizes the difference in the level of reflection between the teacher and the student.
Intuitively, a high epistemic contrast means the teacher frequently pauses to question, check, and revise its steps while the student answers directly; conversely, a low contrast means both behave similarly, with little difference in reflection.

In practice, we quantify epistemic contrast between a teacher context $c$ and a student base context $c_0$ via $\Delta \rho(c, c_0)$.
For any context $c$ applied to the frozen base model $\pi_0$ (specifying its reasoning-mode template and any additional prefix or reference solution), let $\rho(c)$ denote the length-normalized density of reflective markers (e.g., ``wait,'' ``however,'' and ``check''; detailed in \cref{app:diagnosis}) in responses sampled from $\pi_0(\cdot \mid x, c)$.
We define the epistemic contrast between teacher context $c$ and student context $c_0$, measured before training, as
\begin{equation}
  \Delta \rho(c, c_0) \triangleq \rho(c) - \rho(c_0).
  \label{eq:refl_gap}
\end{equation}
Thus, $\Delta \rho(c, c_0)$ provides an estimate of epistemic contrast before training that depends on both sides of the distillation pair: it is positive when the teacher reflects more than the initial student, near zero when both behave similarly, and negative when privileged information suppresses reflection below the student's own mode (as in thinking collapse under \texttt{T}$\to$\texttt{T}).

\subsection{Controlled Study Design}
\label{sec:diag_setup}

To test whether epistemic contrast governs OPSD gains, we conduct a controlled study on Qwen3-1.7B, Qwen3-4B, and Qwen3-8B, holding the student context fixed in non-thinking mode ($c_0 = \texttt{NT}$).
Because $c_0$ is held fixed throughout this controlled study while only the teacher context $c$ varies, we abbreviate $\Delta \rho(c) \triangleq \Delta \rho(c, \texttt{NT}) = \rho(c) - \rho(\texttt{NT})$ below.
In all runs, we train the student for 300 steps under \cref{eq:exact_opsd} using identical training prompts and optimization settings, varying only the privileged context $c$.
Specifically, we construct eight privileged contexts along two axes (listed in \cref{tab:diag_full}):

(i) \emph{reasoning mode}, using the native thinking (\texttt{T}) or non-thinking (\texttt{NT}) template, or prepending a short reflective or direct prefix to the assistant response (\cref{app:prefixes});

(ii) \emph{solution exposure}, providing the full ($100\%$) reference solution, its first $50\%$ or $15\%$ with the final answer removed, length-matched unrelated text, or no solution at all.

By varying the privileged context along these two axes, we induce a wide range of epistemic contrast across the eight contexts.
Before training, we estimate this contrast for each privileged context via $\Delta \rho(c)$ on 100 randomly sampled training problems disjoint from all evaluation benchmarks (four rollouts per problem), measuring reflective-marker density per 1,000 generated tokens.
After training, we evaluate the reasoning performance of all eight distilled students alongside the untrained \texttt{NT} baseline ($\Delta \rho(\texttt{NT}, \texttt{NT}) = 0$, giving nine settings for each model) on held-out AIME24, AIME25, and HMMT25 ($\mathrm{avg@12}$).

\subsection{The Epistemic Contrast Law}
\label{sec:diag_findings}

\begin{figure}[t]
  \centering
  \includegraphics[width=\linewidth]{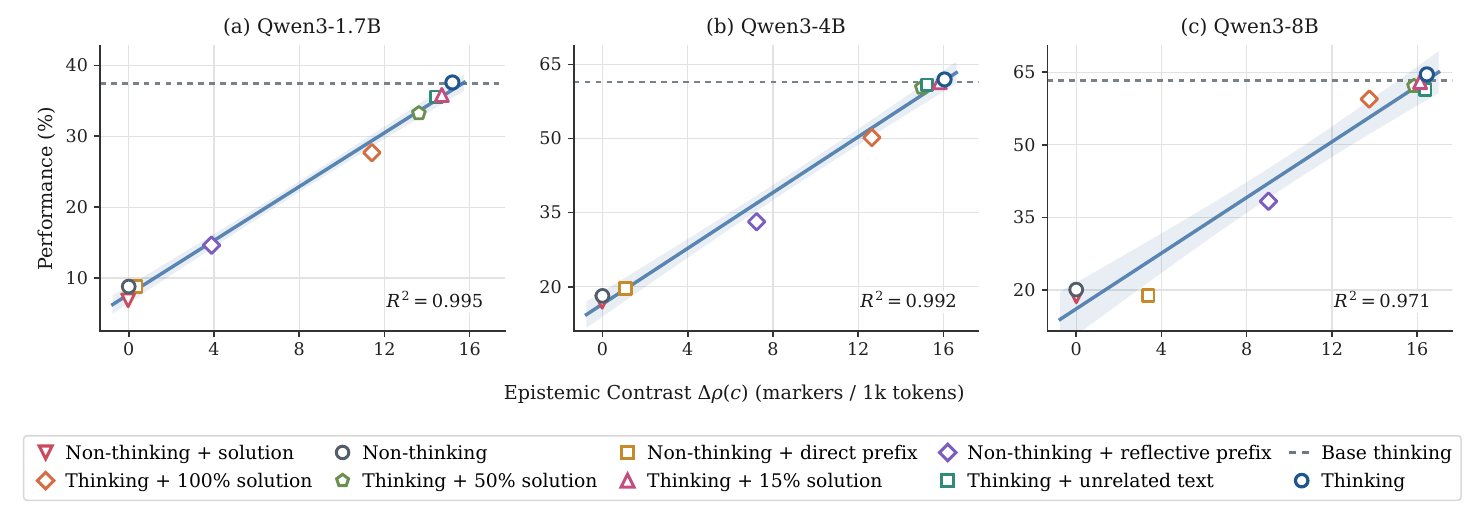}
  \caption{The Epistemic Contrast Law across Qwen3-1.7B, Qwen3-4B, and Qwen3-8B: epistemic contrast $\Delta \rho(c) \triangleq \Delta \rho(c, \texttt{NT})$ versus step-300 competition math accuracy ($\mathrm{avg@12}$ across AIME24, AIME25, and HMMT25).}
  \label{fig:reflection_law}
\end{figure}

\paragraph{Epistemic contrast linearly governs OPSD gains.}
As shown in \cref{fig:reflection_law}, across different privileged contexts $c$, the student's final reasoning performance $\mathrm{Acc}(c)$ closely follows a linear function of epistemic contrast:
\begin{equation}
  \mathrm{Acc}(c) \approx a\,\Delta \rho(c) + b,
  \label{eq:ec_law}
\end{equation}
where linear regression over all nine settings yields a coefficient of determination of $R^2 = 0.995$ on Qwen3-1.7B, $0.992$ on Qwen3-4B, and $0.971$ on Qwen3-8B.
The intercept $b$ closely matches the untrained student baseline, while the slope $a > 0$ measures how effectively each scale converts epistemic contrast into reasoning gains.
We call this regularity the \textbf{Epistemic Contrast Law}.
Notably, diverse interventions---templates, opening prefixes, partial solutions, and unrelated text---all collapse onto this single line, showing that OPSD responds primarily to the induced epistemic contrast rather than a context's form or whether it provides a correct solution.

\paragraph{Distillation gains are predictable before training.}
Moreover, the Epistemic Contrast Law is more than a post-hoc description of training outcomes.
Normally, evaluating a privileged context requires running a full distillation trajectory and testing on held-out benchmarks.
Since $\Delta \rho(c)$ is measured strictly before training---using only a small sample of training prompts, with no gradient updates---the expected gain of a privileged context can be estimated at negligible cost.
In practice, this turns epistemic contrast into a lightweight diagnostic before training that reliably distinguishes strong contexts from weak or harmful ones.

\paragraph{Reference solutions weaken distillation via hindsight shortcuts.}
Showing the teacher more of the reference solution steadily reduces both $\Delta \rho(c)$ and student accuracy across all three scales.
The reason is straightforward: when the derivation is already in the context, the teacher takes hindsight shortcuts.
Instead of checking and revising its own steps, it simply follows the provided solution, shrinking the epistemic contrast that drives student learning.
With a thinking teacher, adding the full solution drops accuracy by up to $11.7$ percentage points, whereas trimming it to $50\%$, $15\%$, or removing it altogether gradually restores performance.
With a non-thinking teacher, the full solution even performs worse than the untrained baseline.
In contrast, length-matched unrelated text keeps epistemic contrast high and consistently beats the full solution.
This rules out context length and confirms that the solution content itself weakens distillation.

\paragraph{Single-context OPSD hits an imitation ceiling.}
Even without reference solutions, standard OPSD still reaches a clear ceiling.
Across all three scales, the best single-context student (trained with the bare thinking teacher) only matches the untrained ``Base thinking'' model (dashed lines in \cref{fig:reflection_law}) and fails to surpass it.
The reason is simple: standard OPSD trains the student to imitate a single teacher distribution, so the student can at best reach that teacher's level.
In other words, its gains are capped by the epistemic contrast that one context can naturally produce.
This reveals a clear limitation of existing methods: breaking past this ceiling requires going beyond passively imitating a single context to directly amplify epistemic contrast, which we address in \cref{sec:method}.

%% file: sections/03_method.tex
\section{Epistemic Contrastive Self-Distillation (\method{})}
\label{sec:method}

Our empirical study in \cref{sec:diagnosis} points to two complementary principles for method design.
First, since OPSD gains scale linearly with epistemic contrast while reference solutions suppress reflection, self-distillation should explicitly widen epistemic contrast using solution-free contexts rather than relying on reference solutions.
Second, imitating a single teacher is inherently capped by that teacher's own level of reflection; surpassing this ceiling requires actively amplifying epistemic contrast beyond any single context, yet $\Delta \rho(c, c_0)$ is only a sequence-level diagnostic and cannot directly guide token-level updates.
Motivated by both findings, we introduce \textbf{Epistemic Contrastive Self-Distillation (\method{})}, which constructs two contrasting solution-free contexts on the same frozen model (\cref{sec:method_contexts}) and amplifies their token-level difference into a static self-distillation target (\cref{sec:method_obj}).

\subsection{Constructing Contrasting Contexts}
\label{sec:method_contexts}

To explicitly widen epistemic contrast without reference solutions, \method{} pairs two solution-free contexts on the same frozen base model $\pi_0$: a \emph{deliberative context} $c_+$ that encourages careful checking and revision, and a \emph{direct context} $c_-$ that encourages an immediate answer.
Rather than modifying the trainable student's input with a direct prompt, both contexts are applied exclusively to $\pi_0$, keeping $\pi_\theta(\cdot \mid x)$ in its clean target mode throughout training and inference.
Decoupling context construction from $\pi_\theta$ avoids train--test mismatch while ensuring that the contrastive target remains static rather than drifting with the updating student (\cref{sec:theory}).
Given a problem $x$ and an on-policy student rollout $y \sim \pi_\theta(\cdot \mid x)$, evaluating $\pi_0$ under $(c_+, c_-)$ at each decoding step $t$ yields a pair of frozen next-token distributions:
\begin{equation}
  \pi_+(\cdot \mid x, y_{<t}) \triangleq \pi_0(\cdot \mid x, y_{<t}, c_+), \qquad \pi_-(\cdot \mid x, y_{<t}) \triangleq \pi_0(\cdot \mid x, y_{<t}, c_-).
  \label{eq:frozen_dists}
\end{equation}

This deliberative-versus-direct pairing applies uniformly across reasoning-mode self-distillation settings, including cross-mode (\texttt{T$\to$NT}), strict non-thinking (\texttt{NT$\to$NT}), strict thinking (\texttt{T$\to$T}), and pure instruction-tuned (\texttt{Instruct}) regimes.
In practice, $(c_+, c_-)$ are constructed by combining native reasoning-mode templates (when available) with short, fixed opening prefixes ($u_+$ and $u_-$); exact per-setting constructions and prefix texts are detailed in \cref{app:prefixes}.

\subsection{Self-Distillation by Amplifying Epistemic Contrast}
\label{sec:method_obj}

To translate epistemic contrast into token-level supervision and amplify it beyond either context alone, we seek a target next-token distribution $\pi$ over $\mathcal{V}$ that favors tokens $v \in \mathcal{V}$ with higher probability under $\pi_+$ than under $\pi_-$.
A natural objective is therefore
\begin{equation}
  \max_{\pi} \; \mathbb{E}_{v \sim \pi}\!\left[\log \frac{\pi_+(v \mid x, y_{<t})}{\pi_-(v \mid x, y_{<t})}\right].
  \label{eq:unreg_opt}
\end{equation}
Since $\pi_+$ and $\pi_-$ use the same frozen model $\pi_0$ and prefix $(x, y_{<t})$, they differ only in the context ($c_+$ versus $c_-$).
Tokens with similar probability under both distributions therefore have log-ratios close to zero.
As a result, \cref{eq:unreg_opt} ignores overall token likelihood and focuses on the shift from $c_-$ to $c_+$, pushing $\pi$ toward tokens favored by $c_+$ (typically those initiating checking or revision) and away from those favored by $c_-$ (typically those leading straight to an answer).

Maximizing \cref{eq:unreg_opt} alone, however, would concentrate probability mass on the token(s) with the largest log-ratio and break linguistic coherence.
We therefore add a KL penalty anchored at the frozen deliberative distribution $\pi_+$:
\begin{equation}
  \max_{\pi} \; \alpha\,\mathbb{E}_{v \sim \pi}\!\left[\log \frac{\pi_+(v \mid x, y_{<t})}{\pi_-(v \mid x, y_{<t})}\right] - D_{\mathrm{KL}}\!\left(\pi \,\|\, \pi_+(\cdot \mid x, y_{<t})\right),
  \label{eq:kl_reg_opt}
\end{equation}
where $\alpha \ge 0$ controls the contrast strength and the KL penalty keeps the target close to $\pi_+$.
This KL-regularized problem admits a unique closed-form maximizer~\citep{rafailov2023direct} (derivation in \cref{app:closed_form}):
\begin{equation}
  \pi_\alpha^*(v \mid x, y_{<t}) \propto \pi_+(v \mid x, y_{<t}) \left(\frac{\pi_+(v \mid x, y_{<t})}{\pi_-(v \mid x, y_{<t})}\right)^{\!\alpha}, \qquad \forall v \in \mathcal{V}.
  \label{eq:epic_target}
\end{equation}
This directly connects single-context OPSD to contrast amplification.
Setting $\alpha = 0$ recovers $\pi_{\alpha=0}^* = \pi_+$, i.e., standard OPSD targeting the single teacher $\pi_+$, while $\alpha > 0$ extrapolates past $\pi_+$ toward tokens favored by $c_+$ over $c_-$ to move beyond the single-context ceiling.

\method{} plugs this static target directly into the exact, unclipped forward-KL objective of \cref{eq:exact_opsd}:
\begin{equation}
  \mathcal{L}_{\mathrm{EpiC}}(\theta) = \mathbb{E}_{x \sim \mathcal{D},\, y \sim \pi_{\mathrm{sg}(\theta)}(\cdot \mid x)}\!\left[\sum_{t=1}^{|y|} D_{\mathrm{KL}}\!\left(\pi_\alpha(\cdot \mid x, y_{<t}) \,\|\, \pi_\theta(\cdot \mid x, y_{<t})\right)\right],
  \label{eq:epic_loss}
\end{equation}
where in implementation $\pi_\alpha$ applies a standard tail plausibility mask and log-ratio clipping to $\pi_\alpha^*$ for numerical stability over large vocabularies (\cref{app:algorithm}).
Each training step requires only two gradient-free forward passes of $\pi_0$ and one student update, uses no reference solutions or verifiers, and requires no extra inference-time forward passes.

%% file: sections/04_theory.tex
\section{Theoretical Analysis}
\label{sec:theory}

In this section, we analyze the optimization objective and convergence behavior of \method{}.
First, we compare \method{} with existing self-distillation objectives in a unified framework and show why it moves beyond a single privileged teacher while keeping a unique global optimum.
Second, we analyze iterative contrastive updates to explain why freezing $\pi_0$ is necessary to prevent drift and collapse.
Throughout, we fix a prefix $(x, y_{<t})$ and write $\pi_+, \pi_-$ for $\pi_+(\cdot \mid x, y_{<t}), \pi_-(\cdot \mid x, y_{<t})$, which are strictly positive on $\mathcal{V}$ under softmax.
All proofs are in \cref{app:proofs}.

\paragraph{Comparison with existing self-distillation objectives.}
To compare \method{} with existing self-distillation objectives, we consider the following optimization framework with two-KL objectives:
\begin{equation}
  \mathcal{F}(\pi; w_+, w_-) \triangleq w_+\,\kl(\pi \,\|\, \pi_+) - w_-\,\kl(\pi \,\|\, \pi_-),
  \label{eq:two_kl}
\end{equation}
where $w_+, w_- \ge 0$ (not both zero) weight the attraction toward $\pi_+$ and repulsion from $\pi_-$, respectively.
The following proposition characterizes how $(w_+, w_-)$ govern the optimization of \cref{eq:two_kl}.

\begin{proposition}
\label{prop:closed_form}
Over next-token distributions $\pi$ on $\mathcal{V}$, the curvature and minimizers of $\mathcal{F}(\pi; w_+, w_-)$ depend on $w_+, w_-$ as follows:
\begin{enumerate}[leftmargin=1.6em,itemsep=0.25em,topsep=0.2em]
  \item If $w_+ > w_- \ge 0$, $\mathcal{F}$ is strictly convex and has a unique interior minimizer, given by $\pi_\alpha^*$ in \cref{eq:epic_target} with $\alpha = w_- / (w_+ - w_-)$.
  In particular, setting $w_+ = 1 + \alpha$ and $w_- = \alpha$ makes minimizing $\mathcal{F}$ equivalent to maximizing \cref{eq:kl_reg_opt}.
  \item If $w_+ = w_- > 0$, $\mathcal{F}$ is linear in $\pi$ and has no unique interior minimizer.
  \item If $0 \le w_+ < w_-$, $\mathcal{F}$ is strictly concave and has no interior minimizer.
\end{enumerate}
\end{proposition}

Since the Hessian of $\mathcal{F}$ is $(w_+ - w_-)\operatorname{diag}(1/\pi)$, the difference $w_+ - w_-$ governs convexity, while $w_-$ governs whether the target can move past $\pi_+$.
In \cref{tab:variational_taxonomy}, we map existing self-distillation objectives onto four weight conditions of \cref{eq:two_kl}.
When $w_+ > 0$ and $w_- = 0$, the objective only pulls $\pi$ toward $\pi_+$: it is strictly convex, yet its unique minimizer remains at $\pi_+$ and cannot surpass a single teacher.
When $w_+ = 0$ and $w_- > 0$, the objective only pushes $\pi$ away from $\pi_-$ and becomes strictly concave, tending to concentrate probability mass on extreme tokens.
When $w_+ = w_- > 0$, attraction and repulsion cancel in curvature, leaving a linear objective with no unique interior minimizer.
Only when $w_+ > w_- > 0$---combining active repulsion with stronger attraction---does $\mathcal{F}$ stay strictly convex while moving its unique minimizer past $\pi_+$.

\begin{table}[tb]
\centering
\caption{Optimization properties of the two-KL objective $\mathcal{F}(\pi; w_+, w_-)$ in \cref{eq:two_kl} across weight conditions; existing methods are grouped by their dominant optimization direction.}
\label{tab:variational_taxonomy}
\footnotesize
\renewcommand{\arraystretch}{1.15}
\setlength{\tabcolsep}{5pt}
\begin{tabularx}{\linewidth}{@{}>{\raggedright\arraybackslash}p{0.19\linewidth}>{\raggedright\arraybackslash}p{0.15\linewidth}>{\raggedright\arraybackslash}X>{\raggedright\arraybackslash}p{0.30\linewidth}@{}}
\toprule
\textbf{Weights} & \textbf{Curvature} & \textbf{Minimizer and effect} & \textbf{Representative methods} \\
\midrule
$w_+ > 0,\; w_- = 0$\newline {\scriptsize (attraction only)}
& Strictly convex
& Unique minimizer at $\pi_+$ (capped by single teacher)
& OPSD \citep{zhao2026opsd}\newline SDPO \citep{hubotter2026sdpo} \\
\arrayrulecolor{black!15}\midrule\arrayrulecolor{black}
$w_+ = 0,\; w_- > 0$\newline {\scriptsize (repulsion only)}
& Strictly concave
& No interior minimizer (tends to collapse)
& TRA \citep{he2026tra}\newline AntiSD \citep{shen2026antisd}\newline Repulsive \citep{baumann2026repulsive} \\
\arrayrulecolor{black!15}\midrule\arrayrulecolor{black}
$w_+ = w_- > 0$\newline {\scriptsize (equal weights)}
& Linear
& No unique interior minimizer
& RLCSD \citep{pan2026rlcsd}\newline CEPO \citep{heakl2026cepo}\newline Contrastive \citep{baumann2026repulsive} \\
\arrayrulecolor{black!15}\midrule\arrayrulecolor{black}
\rowhl
$w_+ > w_- > 0$\newline {\scriptsize (anchored contrast)}
& Strictly convex
& Unique minimizer $\pi_\alpha^*$ beyond $\pi_+$
& \textbf{\method{} (Ours)} \\
\bottomrule
\end{tabularx}
\end{table}

Within this regime ($w_+ > w_- > 0$), the following corollary quantifies how $\alpha = w_- / (w_+ - w_-)$ trades off contrast amplification against KL divergence from $\pi_+$.

\begin{corollary}
\label{cor:contrast_tradeoff}
Let $s(v) \triangleq \log \pi_+(v) - \log \pi_-(v)$ for $v \in \mathcal{V}$.
For all $\alpha \ge 0$, the unique minimizer $\pi_\alpha^*$ in \cref{prop:closed_form} satisfies
\begin{equation}
  \frac{\mathrm{d}}{\mathrm{d}\alpha}\,\E_{\pi_\alpha^*}[s] = \operatorname{Var}_{\pi_\alpha^*}(s),
  \qquad
  \frac{\mathrm{d}}{\mathrm{d}\alpha}\,\kl(\pi_\alpha^* \,\|\, \pi_+) = \alpha\,\operatorname{Var}_{\pi_\alpha^*}(s).
  \label{eq:contrast_tradeoff}
\end{equation}
Whenever $\pi_+ \neq \pi_-$, we have $\operatorname{Var}_{\pi_\alpha^*}(s) > 0$ for every $\alpha \ge 0$, so $\E_{\pi_\alpha^*}[s]$ increases strictly with $\alpha$ and the marginal KL cost per unit contrast gain is $\mathrm{d}\,\kl(\pi_\alpha^* \,\|\, \pi_+) / \mathrm{d}\,\E_{\pi_\alpha^*}[s] = \alpha$.
\end{corollary}

\Cref{cor:contrast_tradeoff} explains why moderate $\alpha$ outperforms both the single teacher ($\alpha = 0$) and overly large $\alpha$.
Near $\alpha = 0$, expected contrast grows linearly at rate $\operatorname{Var}_{\pi_+}(s)$ while $\kl(\pi_\alpha^* \,\|\, \pi_+)$ grows only quadratically ($\approx \alpha^2 \operatorname{Var}_{\pi_+}(s) / 2$), so stepping past $\pi_+$ incurs negligible first-order distortion.
This initial gain directly reflects context disagreement: if $\pi_+ \approx \pi_-$, then $\operatorname{Var}_{\pi_+}(s) \approx 0$ and amplification has little leverage.
Conversely, at large $\alpha$, the marginal KL cost increases linearly with $\alpha$ while $\pi_\alpha^*$ concentrates and $\operatorname{Var}_{\pi_\alpha^*}(s) \to 0$, yielding diminishing returns.

\paragraph{Stability and convergence analysis.}
\method{} computes $\pi_\alpha^*$ directly from the frozen base model $\pi_0$ rather than tracking a repulsive target iteratively.
For comparison, a trust-region repulsive method~\citep{he2026tra,shen2026antisd} with step size $\eta > 0$ and frozen-reference weight $\beta \ge 0$,
\begin{equation}
  \pi^{(k+1)} = \arg\max_{\pi}\;
  \E_{v \sim \pi}\!\left[\log\frac{\pi^{(k)}(v)}{\pi_-(v)}\right]
  - \beta\,\kl(\pi \,\|\, \pi_+)
  - \frac{1}{\eta}\,\kl(\pi \,\|\, \pi^{(k)}),
  \label{eq:trust_region}
\end{equation}
scales log-odds by $\gamma = (1+\eta)/(1+\beta\eta)$ per step (\cref{app:iterative_stab}).
For $\beta \le 1$ (with $\pi_+ \neq \pi_-$), $\gamma \ge 1$ and generic iterates collapse for every $\eta > 0$; for $\beta > 1$, the iterates converge to the same target $\pi_\alpha^*$ with $\alpha = 1/(\beta-1)$, slowing down as $\alpha$ grows ($\gamma \to 1^-$).
Computing $\pi_\alpha^*$ in closed form reaches this fixed point in one step for any $\alpha \ge 0$, decoupling contrast strength from stability.

%% file: sections/05_experiments.tex
\section{Experiments}
\label{sec:experiments}

\subsection{Experimental Setup}
\label{sec:exp_setup}

\paragraph{Models and settings.}
We evaluate four hybrid reasoning models, Qwen3-1.7B, Qwen3-4B, Qwen3-8B \citep{yang2025qwen3}, and SmolLM3-3B \citep{bakouch2025smollm3}, alongside two pure instruction-tuned models, Qwen3-4B-Instruct-2507 and Olmo-3-7B-Instruct \citep{olmo2026olmo3}.
Across these six backbones, we cover all four self-distillation settings from \cref{sec:method_contexts}, totaling 14 configurations.
In each configuration, the student uses the same mode during training and evaluation.

\paragraph{Benchmarks and evaluation.}
For in-domain mathematical reasoning, we evaluate on five competition benchmarks, AIME24, AIME25, HMMT25, AMC23, and AIME26, at $\mathrm{avg@12}$ (with AMC23 at $\mathrm{avg@4}$ in \cref{tab:nt_baselines}), and on MATH-500 at $\mathrm{avg@4}$.
For out-of-domain generalization, we evaluate at $\mathrm{avg@4}$ on SciBench for university science, LogiQA 2.0 for logical reasoning, and LiveCodeBench v6 for code generation.
All benchmarks are scored by accuracy percentage, decoding with temperature $1.0$, top-$p$ $0.95$, and a maximum length of 38,912 tokens.

\paragraph{Training and baselines.}
We train all models for 300 steps on math prompts from OpenThoughts-Math-30K using LoRA with rank $r = 64$, $\alpha_{\mathrm{LoRA}} = 128$, learning rate $5 \times 10^{-6}$, and batch size 32.
\method{} requires no reference solutions and uses a single set of default hyperparameters across all 14 configurations, with $\alpha = 2.0$ and exact unclipped forward KL; full implementation details are provided in \cref{app:implementation}.
We compare \method{} with three families of baselines: supervised fine-tuning and reinforcement learning, namely SFT and GRPO; label-free self-distillation methods, u-OPSD \citep{li2026uopsd} and STONE \citep{chen2026stone}; and privileged-context OPSD methods, including standard OPSD \citep{zhao2026opsd}, Purified OPSD \citep{shen2026purified}, DAPD \citep{wu2026dapd}, and $\beta$-OPSD \citep{xu2026betaopsd}.

\subsection{Main Results}
\label{sec:exp_main}

\begin{table}[t]
\centering
\caption{Comparison with supervised and self-distillation baselines in strict non-thinking mode (\texttt{NT$\to$NT}), using $\mathrm{avg@12}$ on AIME24, AIME25, and HMMT25 and $\mathrm{avg@4}$ on MATH-500 and AMC23 following \citet{chen2026stone}. $\dagger$ marks published results, while other OPSD baselines use their official checkpoints. GT denotes ground-truth solutions or answer verification, $\Delta$ is the gain over \texttt{Base (NT)}$^\dagger$, and bold marks the best score per model.}
\label{tab:nt_baselines}
\footnotesize
\renewcommand{\arraystretch}{1.10}
\setlength{\tabcolsep}{5.2pt}
\begin{tabular}{llcrrrrrrr}
\toprule
Model & Method & GT & AIME24 & AIME25 & HMMT25 & MATH-500 & AMC23 & Avg. & $\Delta$ \\
\midrule
\multirow{10}{*}{Qwen3-4B}
  & Base (\texttt{NT})$^\dagger$ & ---        & 25.8 & 17.8 & 10.8 & 84.1 & 66.3 & 41.0 & --- \\
  \cmidrule(lr){2-10}
  & SFT$^\dagger$        & \checkmark & 26.7 & 19.7 & 13.1 & 84.9 & 69.4 & 42.7 & $+1.8$ \\
  & GRPO$^\dagger$       & \checkmark & 25.0 & 22.5 & 15.0 & 86.2 & 80.6 & 45.9 & $+4.9$ \\
  & OPSD                 & \checkmark & 23.9 & 19.2 & 11.1 & 71.8 & 61.9 & 37.6 & $-3.4$ \\
  & Purified OPSD        & \checkmark & 23.3 & 22.5 & 14.4 & 84.1 & 73.1 & 43.5 & $+2.5$ \\
  & DAPD                 & \checkmark & 30.3 & 22.8 & 13.1 & 87.0 & 76.9 & 46.0 & $+5.0$ \\
  & $\beta$-OPSD         & \checkmark & 19.2 & 18.3 & 11.7 & 81.2 & 61.3 & 38.3 & $-2.6$ \\
  & u-OPSD$^\dagger$     & $\times$   & 37.5 & 27.8 & 14.4 & 86.5 & 81.3 & 49.5 & $+8.5$ \\
  & STONE$^\dagger$      & $\times$   & 43.9 & 33.1 & 21.9 & 88.9 & 83.1 & 54.2 & $+13.2$ \\
  & \cellcolor{atrialight}\textbf{\method{} (Ours)} & \cellcolor{atrialight}$\times$ & \cellcolor{atrialight}\textbf{70.3} & \cellcolor{atrialight}\textbf{59.2} & \cellcolor{atrialight}\textbf{38.3} & \cellcolor{atrialight}\textbf{95.2} & \cellcolor{atrialight}\textbf{95.0} & \cellcolor{atrialight}\textbf{71.6} & \cellcolor{atrialight}$\mathbf{+30.6}$ \\
\midrule
\multirow{10}{*}{Qwen3-8B}
  & Base (\texttt{NT})$^\dagger$ & ---        & 27.5 & 23.3 & 13.6 & 84.1 & 69.4 & 43.6 & --- \\
  \cmidrule(lr){2-10}
  & SFT$^\dagger$        & \checkmark & 26.9 & 21.7 & 11.9 & 84.1 & 72.5 & 43.4 & $-0.1$ \\
  & GRPO$^\dagger$       & \checkmark & 30.6 & 21.9 & 13.1 & 87.9 & 73.8 & 45.4 & $+1.9$ \\
  & OPSD                 & \checkmark & 19.2 & 15.3 &  6.4 & 69.6 & 56.3 & 33.3 & $-10.2$ \\
  & Purified OPSD        & \checkmark & 30.0 & 21.7 & 14.4 & 84.6 & 68.1 & 43.8 & $+0.2$ \\
  & DAPD                 & \checkmark & 30.8 & 26.1 &  9.4 & 85.7 & 73.1 & 45.0 & $+1.5$ \\
  & $\beta$-OPSD         & \checkmark & 25.8 & 18.9 &  8.3 & 83.0 & 68.8 & 41.0 & $-2.6$ \\
  & u-OPSD$^\dagger$     & $\times$   & 45.6 & 34.7 & 18.6 & 89.6 & 83.1 & 54.3 & $+10.7$ \\
  & STONE$^\dagger$      & $\times$   & 65.6 & 50.0 & 32.2 & 93.7 & 90.0 & 66.3 & $+22.7$ \\
  & \cellcolor{atrialight}\textbf{\method{} (Ours)} & \cellcolor{atrialight}$\times$ & \cellcolor{atrialight}\textbf{72.5} & \cellcolor{atrialight}\textbf{68.3} & \cellcolor{atrialight}\textbf{41.9} & \cellcolor{atrialight}\textbf{95.8} & \cellcolor{atrialight}\textbf{93.1} & \cellcolor{atrialight}\textbf{74.3} & \cellcolor{atrialight}$\mathbf{+30.8}$ \\
\bottomrule
\end{tabular}
\end{table}

\begin{table}[t]
\centering
\caption{In-domain ($\mathrm{avg@12}$) and out-of-domain ($\mathrm{avg@4}$) reasoning accuracy across six models and four self-distillation settings. Bold marks \method{} scores that exceed OPSD in the same configuration.}
\label{tab:unified_results}
\footnotesize
\renewcommand{\arraystretch}{1.08}
\setlength{\tabcolsep}{3.0pt}
\resizebox{\linewidth}{!}{%
\begin{tabular}{lllrrrrrrrrrr}
\toprule
& & & \multicolumn{6}{c}{In-Domain Competition Math ($\mathrm{avg@12}$)} & \multicolumn{4}{c}{Out-of-Domain ($\mathrm{avg@4}$)} \\
\cmidrule(lr){4-9} \cmidrule(lr){10-13}
Model & Setting & Method & AIME24 & AIME25 & HMMT25 & AMC23 & AIME26 & Avg. & SciBench & LogiQA & LCB v6 & Avg. \\
\midrule
\multirow{8}{*}[\dimexpr-3\aboverulesep/2-3\belowrulesep/2-3\cmidrulewidth/2\relax]{Qwen3-1.7B}
  & \texttt{NT} & Base & 11.1 & 10.0 &  5.3 & 45.0 &  9.4 & 16.2 & 41.4 & 58.5 & 14.9 & 38.2 \\
  & \texttt{T} & Base & 48.1 & 39.2 & 25.0 & 85.8 & 37.2 & 47.1 & 64.3 & 67.8 & 30.1 & 54.0 \\
  \cmidrule(lr){2-13}
  & \multirow{2}{*}{\texttt{T$\to$NT}} & OPSD & 30.3 & 23.3 & 13.1 & 62.7 & 25.0 & 30.9 & 48.1 & 59.4 & 16.1 & 41.2 \\
  & & \method{} & \textbf{54.7} & \textbf{41.1} & \textbf{28.1} & \textbf{87.9} & \textbf{45.3} & \textbf{51.4} & \textbf{66.3} & \textbf{69.3} & \textbf{17.7} & \textbf{51.1} \\
  \cmidrule(lr){2-13}
  & \multirow{2}{*}{\texttt{NT$\to$NT}} & OPSD & 6.9 & 6.1 & 2.8 & 41.0 & 6.9 & 12.8 & 40.0 & 57.9 & 16.4 & 38.1 \\
  & & \method{} & \textbf{41.9} & \textbf{31.7} & \textbf{21.4} & \textbf{78.8} & \textbf{35.6} & \textbf{41.9} & \textbf{56.8} & \textbf{65.4} & \textbf{19.0} & \textbf{47.0} \\
  \cmidrule(lr){2-13}
  & \multirow{2}{*}{\texttt{T$\to$T}} & OPSD & 39.4 & 28.9 & 21.9 & 75.0 & 32.2 & 39.5 & 54.6 & 67.2 & 28.6 & 50.1 \\
  & & \method{} & \textbf{51.9} & \textbf{41.4} & \textbf{26.9} & \textbf{86.0} & \textbf{45.0} & \textbf{50.3} & \textbf{65.0} & \textbf{70.5} & \textbf{33.3} & \textbf{56.3} \\
\midrule
\multirow{8}{*}[\dimexpr-3\aboverulesep/2-3\belowrulesep/2-3\cmidrulewidth/2\relax]{Qwen3-4B}
  & \texttt{NT} & Base & 24.7 & 18.3 & 11.4 & 71.0 & 15.0 & 28.1 & 60.9 & 69.6 & 26.0 & 52.2 \\
  & \texttt{T} & Base & 74.7 & 66.7 & 42.8 & 96.5 & 63.3 & 68.8 & 76.6 & 76.4 & 48.7 & 67.2 \\
  \cmidrule(lr){2-13}
  & \multirow{2}{*}{\texttt{T$\to$NT}} & OPSD & 59.7 & 49.4 & 31.4 & 89.4 & 50.8 & 56.2 & 71.2 & 70.8 & 24.3 & 55.4 \\
  & & \method{} & \textbf{76.7} & \textbf{70.6} & \textbf{48.3} & \textbf{98.1} & \textbf{66.7} & \textbf{72.1} & \textbf{78.3} & \textbf{76.4} & \textbf{29.9} & \textbf{61.5} \\
  \cmidrule(lr){2-13}
  & \multirow{2}{*}{\texttt{NT$\to$NT}} & OPSD & 23.9 & 19.2 & 11.1 & 62.7 & 17.2 & 26.8 & 56.8 & 70.9 & 23.3 & 50.3 \\
  & & \method{} & \textbf{70.3} & \textbf{59.2} & \textbf{38.3} & \textbf{96.5} & \textbf{62.2} & \textbf{65.3} & \textbf{77.3} & \textbf{72.8} & \textbf{38.4} & \textbf{62.8} \\
  \cmidrule(lr){2-13}
  & \multirow{2}{*}{\texttt{T$\to$T}} & OPSD & 63.1 & 49.7 & 35.6 & 89.6 & 51.9 & 58.0 & 75.0 & 72.9 & 47.3 & 65.1 \\
  & & \method{} & \textbf{75.3} & \textbf{67.5} & \textbf{46.7} & \textbf{96.9} & \textbf{68.1} & \textbf{70.9} & \textbf{79.1} & \textbf{75.9} & \textbf{52.0} & \textbf{69.0} \\
\midrule
\multirow{8}{*}[\dimexpr-3\aboverulesep/2-3\belowrulesep/2-3\cmidrulewidth/2\relax]{Qwen3-8B}
  & \texttt{NT} & Base & 27.2 & 21.1 & 11.9 & 67.7 & 15.8 & 28.8 & 61.4 & 71.6 & 25.7 & 52.9 \\
  & \texttt{T} & Base & 75.8 & 69.2 & 44.7 & 96.9 & 68.3 & 71.0 & 80.0 & 80.5 & 50.6 & 70.4 \\
  \cmidrule(lr){2-13}
  & \multirow{2}{*}{\texttt{T$\to$NT}} & OPSD & 65.0 & 51.1 & 31.1 & 84.4 & 54.4 & 57.2 & 61.1 & 67.8 & 25.3 & 51.4 \\
  & & \method{} & \textbf{77.8} & \textbf{75.3} & \textbf{47.8} & \textbf{96.7} & \textbf{71.1} & \textbf{73.7} & \textbf{79.9} & \textbf{81.6} & \textbf{27.3} & \textbf{62.9} \\
  \cmidrule(lr){2-13}
  & \multirow{2}{*}{\texttt{NT$\to$NT}} & OPSD & 19.2 & 15.3 & 6.4 & 59.4 & 12.2 & 22.5 & 47.6 & 69.4 & 25.4 & 47.5 \\
  & & \method{} & \textbf{72.5} & \textbf{68.3} & \textbf{41.9} & \textbf{95.0} & \textbf{65.0} & \textbf{68.6} & \textbf{79.8} & \textbf{78.1} & \textbf{38.9} & \textbf{65.6} \\
  \cmidrule(lr){2-13}
  & \multirow{2}{*}{\texttt{T$\to$T}} & OPSD & 63.1 & 51.4 & 36.9 & 89.6 & 58.9 & 60.0 & 75.4 & 77.4 & 51.3 & 68.0 \\
  & & \method{} & \textbf{76.7} & \textbf{71.4} & \textbf{46.9} & \textbf{96.7} & \textbf{68.9} & \textbf{72.1} & \textbf{80.9} & \textbf{81.9} & \textbf{52.1} & \textbf{71.6} \\
\midrule
\multirow{8}{*}[\dimexpr-3\aboverulesep/2-3\belowrulesep/2-3\cmidrulewidth/2\relax]{SmolLM3-3B}
  & \texttt{NT} & Base &  9.2 &  8.1 &  2.8 & 45.2 &  3.6 & 13.8 & 37.9 & 38.0 & 17.4 & 31.1 \\
  & \texttt{T} & Base & 44.2 & 40.3 & 24.2 & 86.9 & 47.5 & 48.6 & 57.4 & 43.1 & 32.3 & 44.3 \\
  \cmidrule(lr){2-13}
  & \multirow{2}{*}{\texttt{T$\to$NT}} & OPSD & 0.0 & 0.0 & 0.0 & 1.0 & 0.0 & 0.2 & 1.6 & 27.1 & 11.6 & 13.4 \\
  & & \method{} & \textbf{55.8} & \textbf{41.7} & \textbf{28.3} & \textbf{91.0} & \textbf{52.5} & \textbf{53.9} & \textbf{57.3} & \textbf{45.1} & \textbf{21.3} & \textbf{41.2} \\
  \cmidrule(lr){2-13}
  & \multirow{2}{*}{\texttt{NT$\to$NT}} & OPSD & 0.3 & 0.0 & 0.0 & 0.8 & 0.0 & 0.2 & 5.1 & 34.6 & 13.9 & 17.9 \\
  & & \method{} & \textbf{37.5} & \textbf{26.9} & \textbf{19.2} & \textbf{75.8} & \textbf{35.8} & \textbf{39.1} & \textbf{46.8} & \textbf{47.9} & \textbf{26.3} & \textbf{40.3} \\
  \cmidrule(lr){2-13}
  & \multirow{2}{*}{\texttt{T$\to$T}} & OPSD & 0.3 & 0.0 & 0.0 & 1.9 & 0.3 & 0.5 & 2.6 & 35.2 & 13.4 & 17.1 \\
  & & \method{} & \textbf{48.3} & \textbf{41.4} & \textbf{28.3} & \textbf{92.1} & \textbf{49.2} & \textbf{51.9} & \textbf{59.3} & \textbf{47.8} & \textbf{35.9} & \textbf{47.6} \\
\midrule
\multirow{3}{*}{Qwen3-4B-Inst}
  & \multirow{3}{*}{\texttt{Instruct}} & Base & 58.6 & 44.7 & 30.6 & 94.2 & 57.2 & 57.1 & 76.1 & 76.3 & 33.6 & 62.0 \\
  & & OPSD & 55.3 & 41.7 & 27.8 & 91.7 & 50.3 & 53.3 & 78.5 & 75.9 & 31.9 & 62.1 \\
  & & \method{} & \textbf{68.1} & \textbf{60.0} & \textbf{34.4} & \textbf{94.6} & \textbf{63.3} & \textbf{64.1} & 78.4 & \textbf{78.5} & \textbf{37.7} & \textbf{64.9} \\
\midrule
\multirow{3}{*}{Olmo-3-7B-Inst}
  & \multirow{3}{*}{\texttt{Instruct}} & Base & 51.7 & 40.8 & 23.6 & 89.4 & 44.7 & 50.0 & 58.5 & 55.8 & 24.3 & 46.2 \\
  & & OPSD & 35.6 & 28.9 & 15.0 & 76.0 & 31.9 & 37.5 & 58.1 & 50.6 & 22.3 & 43.7 \\
  & & \method{} & \textbf{58.9} & \textbf{44.7} & \textbf{35.6} & \textbf{93.8} & \textbf{57.8} & \textbf{58.1} & \textbf{68.1} & \textbf{59.5} & \textbf{27.9} & \textbf{51.8} \\
\bottomrule
\end{tabular}}
\end{table}

\paragraph{Strict non-thinking baselines.}
As shown in \cref{tab:nt_baselines}, \method{} achieves the best score on all five benchmarks without reference solutions or verifiers, raising the average from $41.0$ to $71.6$ on Qwen3-4B and from $43.6$ to $74.3$ on Qwen3-8B.
Supervised baselines and solution-conditioned OPSD variants, including GRPO, Purified OPSD, DAPD, and $\beta$-OPSD, gain at most $5.0$ points on Qwen3-4B and $1.9$ points on Qwen3-8B, trailing \method{} by more than $25$ points.
Label-free baselines such as u-OPSD and STONE perform better, yet \method{} still exceeds STONE by $17.4$ points on Qwen3-4B and $8.0$ points on Qwen3-8B.
These gains are most pronounced on the hardest AIME and HMMT benchmarks, peaking at $+26.4$ points over STONE on AIME24 for Qwen3-4B and $+18.3$ points over STONE on AIME25 for Qwen3-8B.
On these problems, non-thinking models rarely produce accurate self-generated solutions, and solution-conditioned teachers offer little reflection contrast in non-thinking mode.
In contrast, \method{} bypasses both bottlenecks by directly amplifying reflective behavior.

\paragraph{Scaling across families and settings.}
Across six models and four settings in \cref{tab:unified_results}, \method{} improves in-domain mathematical accuracy over the matched-mode base model in all 14 configurations.
In cross-mode \texttt{T$\to$NT}, every hybrid model surpasses its native \texttt{Base (T)} baseline by $2.7$ to $5.3$ points on the five-benchmark average, confirming that contrast amplification moves beyond the single-teacher ceiling.
Even without thinking templates, \texttt{NT$\to$NT} adds $25.3$ to $39.8$ points over \texttt{Base (NT)} across all four hybrid models, and pure \texttt{Instruct} models gain $7.0$ and $8.1$ points on Qwen3-4B-Inst and Olmo-3-7B-Inst.
In strict \texttt{T$\to$T}, \method{} adds a further $1.1$ to $3.3$ points over native thinking, and outperforms Purified OPSD under the same 300-step protocol without reference solutions (\cref{app:same_protocol}).

\paragraph{Training stability.}
Under the unified 300-step schedule in \cref{tab:unified_results}, \method{} outperforms standard OPSD across all 14 configurations, whereas standard OPSD degrades below the base model in 11 of them and collapses on SmolLM3-3B.
Even in the three Qwen3 \texttt{T$\to$NT} settings where standard OPSD improves, it still trails \method{} by $15.9$ to $20.5$ points.
As illustrated in \cref{fig:dynamics}, \method{} improves steadily through step 300 across all four settings without requiring early stopping.
This stability aligns with \cref{sec:theory}: anchoring the contrastive target on the frozen model $\pi_0$ prevents both hindsight shortcuts and iterative target drift.

\paragraph{Out-of-domain generalization.}
Although trained solely on solution-free math prompts, \method{} raises the three-benchmark out-of-domain average in \cref{tab:unified_results} over both the base model and standard OPSD in all 14 configurations.
Non-thinking students gain $8.8$ to $12.9$ points over \texttt{Base (NT)}, including up to $13.1$ points on LiveCodeBench v6 (full difficulty breakdown and CIs in \cref{app:lcb}), while \texttt{T$\to$T} and \texttt{Instruct} models add $1.2$ to $5.6$ points.
Because training never includes scientific, logical, or coding data, these gains indicate that \method{} instills general reflective reasoning rather than math-specific patterns.

\subsection{Ablation Studies}
\label{sec:exp_ablations}

\begin{figure}[t]
  \centering
  \includegraphics[width=\linewidth]{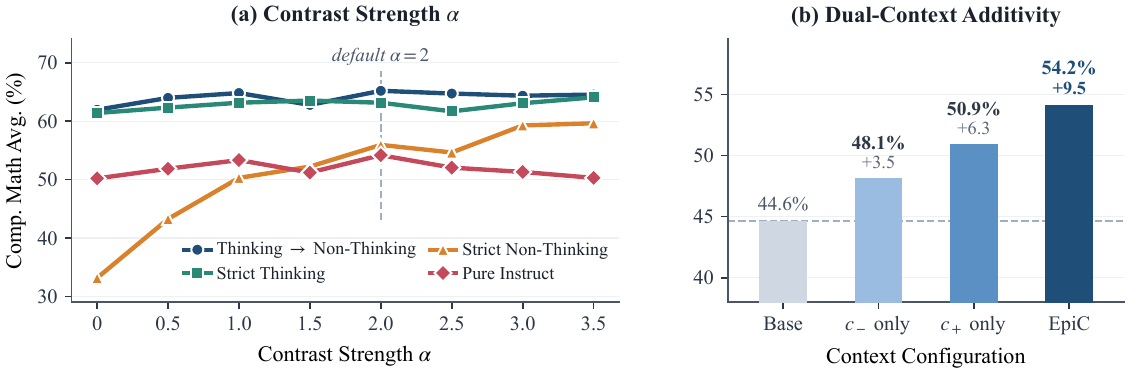}
  \caption{Ablation studies on Qwen3-4B and Qwen3-4B-Instruct-2507: (a) contrast strength $\alpha \in [0, 3.5]$ across all four self-distillation settings, and (b) individual and combined contributions of $c_+$ and $c_-$ on Qwen3-4B-Instruct-2507.}
  \label{fig:ablations}
\end{figure}

We next ablate the contrast strength $\alpha$ and the deliberative and direct contexts $c_+$ and $c_-$ in \cref{fig:ablations}, reporting the $\mathrm{avg@12}$ average over AIME24, AIME25, and HMMT25.
Supplementary ablations on divergence choice, prefix design, and multi-seed stability are provided in \cref{app:opt_ablations}.

\paragraph{Contrast strength $\alpha$.}
As shown in \cref{fig:ablations}a, \method{} outperforms single-context distillation in all four settings without collapse up to $\alpha = 3.5$.
At the default $\alpha = 2.0$, it raises the four-setting average from $51.7\%$ at $\alpha = 0$ to $59.6\%$.
Most of this gain appears between $\alpha = 0$ and $\alpha = 2.0$, matching the fast initial gain and growing KL cost of \cref{cor:contrast_tradeoff}.
Beyond $\alpha = 2.0$, \texttt{T$\to$NT} and \texttt{T$\to$T} remain stable, \texttt{Instruct} tapers from $54.2\%$ toward its single-context baseline at $50.3\%$, and \texttt{NT$\to$NT} increases more gradually from $55.9\%$ to $59.6\%$ after its steep rise from $33.1\%$.
Overall, $\alpha = 2.0$ works reliably across all four settings without per-setting tuning.

\paragraph{Contributions of $c_+$ and $c_-$.}
In \cref{fig:ablations}b, both the deliberative context $c_+$ and the direct context $c_-$ contribute independently to \method{}'s gains on Qwen3-4B-Instruct-2507.
Specifically, repelling from $c_-$ alone adds $3.5$ points over the base model and attracting toward $c_+$ alone adds $6.3$ points; combining both reaches $9.5$ points, nearly the sum of the two effects.
This confirms that discouraging direct answers and encouraging reflective reasoning provide complementary supervision.

\subsection{Compute-Matched Test-Time Scaling}
\label{sec:exp_tts}

\begin{figure}[t]
  \centering
  \includegraphics[width=\linewidth]{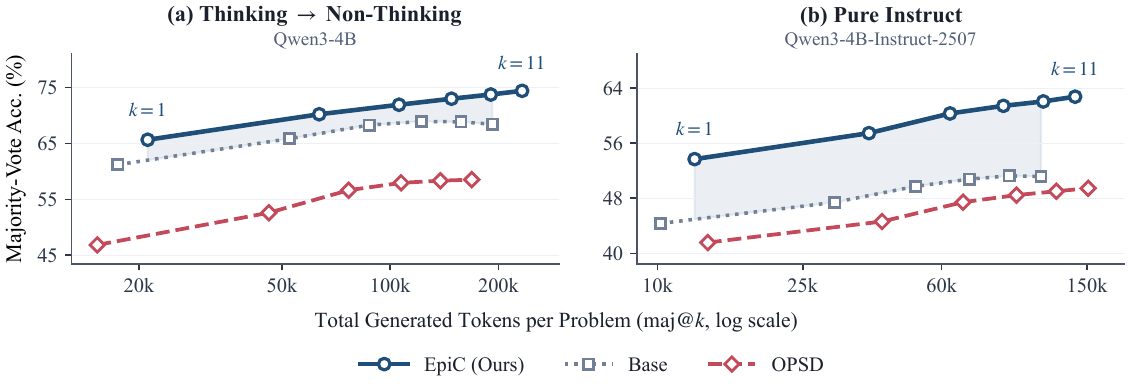}
  \caption{Compute-matched test-time scaling ($\mathrm{maj@}k$, $k \in \{1, 3, 5, 7, 9, 11\}$) versus total generated tokens on competition math (AIME24, AIME25, HMMT25).}
  \label{fig:majk_scaling}
\end{figure}

Because \method{} lengthens responses relative to non-thinking and instruct baselines (\cref{app:bootstrap}), a key question is whether its gains stem merely from spending more inference tokens.
Following budget-aware and compute-matched evaluation protocols \citep{wang2024tokeneconomies,snell2025scaling}, we control for total generated tokens via unbiased majority voting ($\mathrm{maj@}k$, odd $k \in \{1, \dots, 11\}$ over 12 rollouts) on AIME24, AIME25, and HMMT25 (\cref{fig:majk_scaling}).
Across the entire compute frontier, \method{} strictly dominates both Base (native thinking Qwen3-4B in panel~a; Qwen3-4B-Instruct-2507 in panel~b) and standard OPSD: it leads native thinking Base by $+5.3$ points at matched compute in \texttt{T$\to$NT}, while on Qwen3-4B-Instruct-2507 even single-sample \method{} ($53.7\%$, $12.7\text{k}$ tokens) beats 11-sample majority voting from Base ($51.2\%$, $112.2\text{k}$ tokens) and OPSD ($49.5\%$, $151.1\text{k}$ tokens).
This reveals the core insight: \method{} does not merely trade extra tokens for accuracy, but raises \emph{per-token reasoning quality} by allocating generation to productive verification and revision, remaining complementary to parallel test-time scaling.

%% file: sections/06_related.tex
\section{Related Work}
\label{sec:related}

\paragraph{On-policy self-distillation and teacher contexts.}
On-policy distillation trains a student with dense token-level teacher distributions along the student's own rollouts, avoiding the exposure bias of off-policy supervised fine-tuning and distillation \citep{agarwal2024gkd,gu2024minillm}.
Combining this idea with context distillation \citep{snell2022context}, On-Policy Self-Distillation (OPSD) uses a frozen copy of the student conditioned on a reference solution as the teacher \citep{zhao2026opsd}, while SDPO and SDFT apply self-distillation to environment feedback and in-context demonstrations \citep{hubotter2026sdpo,shenfeld2026sdft}.
Follow-up methods pair OPSD with outcome verification or reinforcement learning to improve scaling and credit assignment \citep{hossain2026oasis,yue2026sipo,wang2026ogopsd}.
Others replace ground-truth solutions with self-constructed teacher contexts, such as majority-vote rollouts in u-OPSD \citep{li2026uopsd}, synthetic stepping-stone problems in STONE \citep{chen2026stone}, multi-round reflection traces in ReTeach \citep{tang2026reteach}, and unverified privileged hints \citep{radevski2026noverified}.
These methods seek more informative contexts for a single teacher distribution; \method{} instead learns from the contrast between two solution-free contexts of the same model.

\paragraph{Auditing privileged information and thinking collapse.}
Recent diagnostic studies challenge the assumption that privileged teachers transfer solution knowledge in OPSD.
Controlled audits find that teacher conditioning often reflects context-induced behavioral shifts rather than solution content \citep{ichihara2026dissecting,zhang2026whatpi,li2026diagnosing,adhinarta2026does}, that shuffled solutions can rival or beat matched ones \citep{zheng2026shuffled}, and that privileged guidance frequently degrades across reasoning modes \citep{qiu2026audit}.
In long-chain-of-thought models, exposing the teacher to reference solutions induces \emph{thinking collapse} by suppressing backtracking, verification, and hesitation \citep{shen2026purified,green2026automatisation}.
To counter this collapse, recent work introduces PMI purification \citep{shen2026purified}, dual-anchored policy distillation \citep{wu2026dapd}, dual-perspective adaptation \citep{peng2026collapse}, teacher steering \citep{chen2026steering}, termination-aware objectives \citep{he2026termination}, and inference recentering \citep{wang2026recentering}.
In parallel, optimization analyses reveal entropy overshoot under fixed KL directions \citep{liu2026e2opsd} and prove that pointwise KL clipping reverses high-divergence gradients into local repulsion \citep{huang2026clipping,he2026tra}.
Our study complements these audits with a controlled comparison under exact, unclipped forward KL, relating pre-distillation reflection differences to subsequent student accuracy through the Epistemic Contrast Law.

\paragraph{Repulsive and contrastive self-distillation.}
Moving beyond single-teacher imitation, a third line of work modifies the distillation target via repulsion, extrapolation, or dual-teacher contrast.
Repulsive methods---including TRA \citep{he2026tra}, repulsive self-distillation \citep{baumann2026repulsive}, and anti-self-distillation \citep{shen2026antisd}---invert supervision from a privileged teacher to promote exploration, while logit-mixing and reward-extrapolation objectives directly amplify the teacher--student gap \citep{xu2026betaopsd,huang2026ecos}.
Contrastive self-distillation instead contrasts teachers conditioned on correct versus incorrect solutions or verified evidence, either standalone \citep{baumann2026repulsive} or inside RLVR and dual-branch frameworks \citep{pan2026rlcsd,heakl2026cepo,wu2026crpo,hou2026dualbranch}, or contrasts against weaker teachers constructed to fail \citep{won2026fail}.
At inference time, contrastive decoding similarly subtracts an amateur model from an expert model under a plausibility filter \citep{li2023contrastive}, which motivates our tail guardrails.
\method{} uses two frozen contexts rather than a moving-student numerator or verifier-selected teacher pair, and distills their contrast into the student to avoid the additional inference cost of contrastive decoding.

%% file: sections/07_conclusion.tex
\section{Conclusion}
\label{sec:conclusion}

Our study identifies epistemic contrast between teacher and student as a key driver of On-Policy Self-Distillation (OPSD): reference solutions can suppress reflection, while the pre-distillation reflection gap closely predicts subsequent reasoning accuracy.
Building on this finding, we introduce Epistemic Contrastive Self-Distillation (\method{}), which turns the contrast between deliberative and direct contexts of the same frozen model into a static distillation target, without reference solutions or verifiers.
Our theoretical analysis characterizes this target's optimality and the role of frozen anchoring in stable distribution updates.
Across six models, three families, and all four self-distillation settings, \method{} improves both in-domain and out-of-domain averages in every evaluated configuration, outperforms standard OPSD, and remains stable over extended training.
These results highlight epistemic contrast as a practical means of strengthening a model's existing reasoning capabilities through self-distillation.

%% file: sections/appendix.tex
\section{Theoretical Proofs}
\label{app:proofs}

Throughout, fix a decoding prefix $(x, y_{<t})$ and write $\pi_+(v) \triangleq \pi_0(v \mid x, y_{<t}, c_+)$ and $\pi_-(v) \triangleq \pi_0(v \mid x, y_{<t}, c_-)$ over the finite vocabulary $\mathcal{V}$, with $\pi_+(v), \pi_-(v) > 0$ for all $v \in \mathcal{V}$ under softmax, and let $s(v) \triangleq \log \pi_+(v) - \log \pi_-(v)$.

\subsection{Proof of \cref{prop:closed_form}}
\label{app:closed_form}

\begin{proof}
Using $\kl(\pi \,\|\, q) = -H(\pi) - \E_\pi[\log q]$, where $H(\pi) = -\sum_{v \in \mathcal{V}} \pi(v)\log \pi(v)$ is Shannon entropy, we expand \cref{eq:two_kl}:
\begin{equation}
  \mathcal{F}(\pi; w_+, w_-)
  = (w_+ - w_-)\sum_{v \in \mathcal{V}} \pi(v)\log \pi(v)
  - \sum_{v \in \mathcal{V}} \pi(v)\bigl(w_+\log \pi_+(v) - w_-\log \pi_-(v)\bigr).
  \label{eq:app_expand}
\end{equation}
Its Hessian on the interior of the probability simplex over $\mathcal{V}$ is diagonal with entries $(w_+ - w_-)/\pi(v)$.
This yields the three cases:
\begin{enumerate}[leftmargin=1.6em,itemsep=0.25em,topsep=0.2em]
  \item \emph{$w_+ > w_- \ge 0$.} Every diagonal Hessian entry is strictly positive, so $\mathcal{F}$ is strictly convex; moreover, $\partial \mathcal{F}/\partial \pi(v) \to -\infty$ as $\pi(v) \to 0^+$, so the unique minimizer lies strictly in the interior.
  Forming the Lagrangian $\mathcal{F}(\pi; w_+, w_-) + \nu(\sum_v \pi(v) - 1)$ and setting its gradient to zero gives
  \begin{equation}
    (w_+ - w_-)\bigl(\log \pi(v) + 1\bigr) - w_+\log \pi_+(v) + w_-\log \pi_-(v) + \nu = 0.
  \end{equation}
  Dividing by $w_+ - w_- > 0$ and setting $\alpha = w_- / (w_+ - w_-) \ge 0$ (so $w_+ / (w_+ - w_-) = 1 + \alpha$) yields $\log \pi(v) = \log \pi_+(v) + \alpha\,s(v) - \text{const}$, whose normalized solution is $\pi_\alpha^*$ in \cref{eq:epic_target}.
  In particular, substituting $w_+ = 1 + \alpha$ and $w_- = \alpha$ into \cref{eq:app_expand} gives
  \begin{equation}
    \mathcal{F}(\pi; 1+\alpha, \alpha)
    = \kl(\pi \,\|\, \pi_+) - \alpha\,\E_{\pi}[s],
  \end{equation}
  which is the exact negative of \cref{eq:kl_reg_opt}. (The same Lagrangian step gives $\pi_\alpha(v; \tilde{s}) \propto \pi_+(v)\exp(\alpha \tilde{s}(v))$ for any bounded score $\tilde{s}$.)
  \item \emph{$w_+ = w_- > 0$.} The entropy term vanishes in \cref{eq:app_expand}, leaving $\mathcal{F}(\pi; w_+, w_-) = -w_+\,\E_{\pi}[s]$, which is linear in $\pi$ and attains its minimum on the simplex face supported on $\arg\max_v s(v)$ rather than at a unique interior point.
  \item \emph{$0 \le w_+ < w_-$.} Every diagonal Hessian entry is strictly negative, so $\mathcal{F}$ is strictly concave and attains its minimum only at boundary vertices of the simplex, with no interior minimizer. \qedhere
\end{enumerate}
\end{proof}

\subsection{Proof of \cref{cor:contrast_tradeoff}}
\label{app:contrast_tradeoff}

\begin{proof}
Write $\pi_\alpha^*(v) = \pi_+(v)\exp(\alpha s(v)) / Z_\alpha$ with $Z_\alpha = \sum_{v' \in \mathcal{V}} \pi_+(v')\exp(\alpha s(v'))$.
Differentiating $\log Z_\alpha$ with respect to $\alpha$ gives the standard exponential-family cumulant identities:
\begin{equation}
  \frac{\mathrm{d}}{\mathrm{d}\alpha}\log Z_\alpha = \E_{\pi_\alpha^*}[s],
  \qquad
  \frac{\mathrm{d}}{\mathrm{d}\alpha}\,\E_{\pi_\alpha^*}[s]
  = \frac{\mathrm{d}^2}{\mathrm{d}\alpha^2}\log Z_\alpha
  = \E_{\pi_\alpha^*}[s^2] - \bigl(\E_{\pi_\alpha^*}[s]\bigr)^2
  = \operatorname{Var}_{\pi_\alpha^*}(s).
\end{equation}
Next, substitute $\log(\pi_\alpha^*(v)/\pi_+(v)) = \alpha s(v) - \log Z_\alpha$ into the KL divergence:
\begin{equation}
  \kl(\pi_\alpha^* \,\|\, \pi_+) = \alpha\,\E_{\pi_\alpha^*}[s] - \log Z_\alpha.
\end{equation}
Differentiating with respect to $\alpha$ yields
\begin{equation}
  \frac{\mathrm{d}}{\mathrm{d}\alpha}\,\kl(\pi_\alpha^* \,\|\, \pi_+)
  = \E_{\pi_\alpha^*}[s] + \alpha\,\frac{\mathrm{d}}{\mathrm{d}\alpha}\,\E_{\pi_\alpha^*}[s] - \frac{\mathrm{d}}{\mathrm{d}\alpha}\log Z_\alpha
  = \alpha\,\operatorname{Var}_{\pi_\alpha^*}(s).
\end{equation}
Whenever $\pi_+ \neq \pi_-$, $s$ is non-constant on $\mathcal{V}$; because $\pi_\alpha^*$ has full support over $\mathcal{V}$ for every $\alpha \ge 0$, $\operatorname{Var}_{\pi_\alpha^*}(s) > 0$.
Hence $\E_{\pi_\alpha^*}[s]$ increases strictly with $\alpha$, and by the chain rule, $\mathrm{d}\,\kl(\pi_\alpha^* \,\|\, \pi_+) / \mathrm{d}\,\E_{\pi_\alpha^*}[s] = \alpha$.
\end{proof}

\subsection{Proof of Iterative Stability}
\label{app:iterative_stab}

\begin{proof}
At step $k$ of \cref{eq:trust_region}, the objective is strictly concave because $\beta + 1/\eta > 0$.
Introducing a Lagrange multiplier $\nu_k$ for $\sum_v \pi(v) = 1$ and setting the derivative with respect to $\pi(v)$ to zero gives
\begin{equation}
  \log\frac{\pi^{(k)}(v)}{\pi_-(v)}
  - \beta\left(\log\frac{\pi(v)}{\pi_+(v)} + 1\right)
  - \frac{1}{\eta}\left(\log\frac{\pi(v)}{\pi^{(k)}(v)} + 1\right)
  - \nu_k = 0.
\end{equation}
Multiplying by $\eta$, collecting $\log \pi(v)$, and dividing by $1 + \beta\eta > 0$ yields the exact log-space recurrence
\begin{equation}
  \ell^{(k+1)}(v)
  = \gamma\,\ell^{(k)}(v)
  + \frac{\beta\eta}{1+\beta\eta}\log \pi_+(v)
  - \frac{\eta}{1+\beta\eta}\log \pi_-(v)
  - C_k,
  \qquad \gamma \triangleq \frac{1+\eta}{1+\beta\eta},
\end{equation}
where $\ell^{(k)}(v) \triangleq \log \pi^{(k)}(v)$ and $C_k$ is the normalizing constant.
Taking pairwise differences $d^{(k)}(v', v) \triangleq \ell^{(k)}(v') - \ell^{(k)}(v)$ eliminates $C_k$:
\begin{equation}
  d^{(k+1)}(v', v)
  = \gamma\,d^{(k)}(v', v)
  + \frac{\beta\eta}{1+\beta\eta}\log\frac{\pi_+(v')}{\pi_+(v)}
  - \frac{\eta}{1+\beta\eta}\log\frac{\pi_-(v')}{\pi_-(v)}.
  \label{eq:app_diff_recurrence}
\end{equation}
\begin{itemize}[leftmargin=1.4em,itemsep=0.25em,topsep=0.2em]
  \item \emph{$\beta > 1$ ($0 < \gamma < 1$).} \Cref{eq:app_diff_recurrence} is an affine contraction with $1 - \gamma = (\beta - 1)\eta / (1 + \beta\eta) > 0$ and unique fixed point
  \begin{equation}
    d^*(v', v)
    = \frac{\beta}{\beta - 1}\log\frac{\pi_+(v')}{\pi_+(v)}
    - \frac{1}{\beta - 1}\log\frac{\pi_-(v')}{\pi_-(v)}
    = \log\frac{\pi_\alpha^*(v')}{\pi_\alpha^*(v)},
    \qquad \alpha = \frac{1}{\beta - 1} > 0,
  \end{equation}
  converging geometrically at rate $\gamma^k$; as $\alpha \to \infty$ ($\beta \to 1^+$), $\gamma \to 1^-$.
  \item \emph{$\beta = 1$ ($\gamma = 1$).} Whenever $\pi_+ \neq \pi_-$, \cref{eq:app_diff_recurrence} adds a constant increment $\eta(s(v') - s(v))/(1+\eta)$ at each step, so $\pi^{(k)}$ collapses onto $\arg\max_v s(v)$.
  \item \emph{$0 \le \beta < 1$ ($\gamma > 1$).} Writing $d^{(k)}(v',v) - d^*(v',v) = \gamma^k(d^{(0)}(v',v) - d^*(v',v))$ shows that generic initializations diverge geometrically in log-odds, concentrating $\pi^{(k)}$ doubly-exponentially onto the simplex boundary. \qedhere
\end{itemize}
\end{proof}

\section{Controlled Diagnostic Details}
\label{app:diagnosis}

\subsection{Reflection-Marker Lexicon}
\label{app:lexicon}

To measure the reflection density $\rho(c)$ in \cref{sec:diag_setup}, we count case-insensitive word-boundary matches across the eight non-overlapping reflective and self-verifying marker categories listed in \cref{tab:refl_lexicon}.
For each generated response of $L$ tokens containing $N_{\mathrm{refl}}$ total matches across these eight categories, the per-response reflection density is $1000 \cdot N_{\mathrm{refl}} / \max(L, 1)$, and $\rho(c)$ averages this quantity over all 400 pre-distillation rollouts sampled from $\pi_0(\cdot \mid x, c)$ (100 disjoint training problems $\times$ 4 samples per problem).

\begin{table}[htbp]
\centering
\caption{Reflection-marker lexicon.}
\label{tab:refl_lexicon}
\footnotesize
\renewcommand{\arraystretch}{1.06}
\setlength{\tabcolsep}{6pt}
\begin{tabular}{ll|ll}
\toprule
Category & Regular Expression & Category & Regular Expression \\
\midrule
\texttt{wait}          & \texttt{\textbackslash bwait\textbackslash b}                                       & \texttt{however}       & \texttt{\textbackslash bhowever\textbackslash b} \\
\texttt{hmm}           & \texttt{\textbackslash bhmm+\textbackslash b}                                       & \texttt{alternatively} & \texttt{\textbackslash balternatively\textbackslash b} \\
\texttt{check}         & \texttt{\textbackslash b(check|checking|recheck|double[- ]check)\textbackslash b}   & \texttt{maybe}         & \texttt{\textbackslash b(maybe|perhaps)\textbackslash b} \\
\texttt{verify}        & \texttt{\textbackslash b(verify|verifying|verification)\textbackslash b}            & \texttt{let\_me}       & \texttt{\textbackslash blet me\textbackslash b} \\
\bottomrule
\end{tabular}
\end{table}

\subsection{Extended Three-Scale Diagnostic Results}
\label{app:diag_full}

\cref{tab:diag_full} gives the per-benchmark breakdown supporting \cref{fig:reflection_law} across all three Qwen3 scales and nine teacher-context conditions (fixed student $c_0 = \texttt{NT}$, 300 steps, \cref{eq:exact_opsd}).
AIME24, AIME25, and HMMT25 use $\mathrm{avg@12}$, MATH-500 uses $\mathrm{avg@4}$, and Comp.\ Avg.\ averages the three competition benchmarks (accuracies in \%).

\begin{table}[htbp]
\centering
\caption{Nine-context diagnostic results across Qwen3-1.7B, Qwen3-4B, and Qwen3-8B.}
\label{tab:diag_full}
\footnotesize
\renewcommand{\arraystretch}{1.03}
\setlength{\tabcolsep}{4.2pt}
\resizebox{\linewidth}{!}{%
\begin{tabular}{llrrrrrrr}
\toprule
Model & Frozen Teacher Context $c$ & $\rho(c)$ & $\Delta \rho(c)$ & AIME24 & AIME25 & HMMT25 & Comp.\ Avg. & MATH-500 \\
\midrule
\multirow{9}{*}{\shortstack[l]{Qwen3-1.7B\\($R^2=0.995$)}}
  & Non-thinking + solution          &  0.59 & $-0.03$  & 11.4 &  6.1 &  3.1 &  6.9 & 70.8 \\
  & Non-thinking (untrained base)    &  0.62 &  $0.00$  & 11.1 & 10.0 &  5.3 &  8.8 & 72.7 \\
  & Non-thinking + direct prefix     &  0.97 & $+0.34$  & 11.4 & 10.3 &  4.7 &  8.8 & 70.5 \\
  & Non-thinking + reflective prefix &  4.51 & $+3.89$  & 18.9 & 14.4 & 10.6 & 14.6 & 79.6 \\
  & Thinking + 100\% solution        & 12.03 & $+11.41$ & 39.2 & 27.5 & 16.4 & 27.7 & 87.5 \\
  & Thinking + 50\% solution         & 14.24 & $+13.62$ & 45.3 & 33.1 & 21.4 & 33.2 & 90.4 \\
  & Thinking + unrelated text        & 15.07 & $+14.45$ & 49.2 & 33.3 & 24.2 & 35.6 & 90.0 \\
  & Thinking + 15\% solution         & 15.32 & $+14.69$ & 48.6 & 35.6 & 23.3 & 35.8 & 90.7 \\
  & Thinking (bare) & 15.81 & $+15.19$ & 52.5 & 36.1 & 24.2 & \textbf{37.6} & 91.0 \\
\midrule
\multirow{9}{*}{\shortstack[l]{Qwen3-4B\\($R^2=0.992$)}}
  & Non-thinking + solution          &  0.69 & $-0.02$  & 22.2 & 17.5 & 11.1 & 16.9 & 82.4 \\
  & Non-thinking (untrained base)    &  0.71 &  $0.00$  & 24.7 & 18.3 & 11.4 & 18.2 & 84.1 \\
  & Non-thinking + direct prefix     &  1.78 & $+1.07$  & 25.6 & 21.1 & 12.2 & 19.6 & 78.0 \\
  & Non-thinking + reflective prefix &  7.94 & $+7.23$  & 40.8 & 35.0 & 23.6 & 33.1 & 90.8 \\
  & Thinking + 100\% solution        & 13.35 & $+12.64$ & 66.4 & 51.4 & 32.8 & 50.2 & 93.0 \\
  & Thinking + 50\% solution         & 15.69 & $+14.99$ & 71.7 & 65.3 & 43.9 & 60.3 & 95.3 \\
  & Thinking + unrelated text        & 15.93 & $+15.23$ & 73.6 & 66.4 & 42.5 & 60.8 & 94.8 \\
  & Thinking + 15\% solution         & 16.53 & $+15.82$ & 74.4 & 67.2 & 42.5 & 61.4 & 95.0 \\
  & Thinking (bare) & 16.76 & $+16.05$ & 74.2 & 68.3 & 43.3 & \textbf{61.9} & 95.3 \\
\midrule
\multirow{9}{*}{\shortstack[l]{Qwen3-8B\\($R^2=0.971$)}}
  & Non-thinking + solution          &  0.61 & $+0.00$  & 25.3 & 19.4 & 11.4 & 18.7 & 84.2 \\
  & Non-thinking (untrained base)    &  0.60 &  $0.00$  & 27.2 & 21.1 & 11.9 & 20.1 & 84.2 \\
  & Non-thinking + direct prefix     &  3.98 & $+3.37$  & 26.1 & 20.6 & 10.0 & 18.9 & 76.9 \\
  & Non-thinking + reflective prefix &  9.62 & $+9.02$  & 51.4 & 38.6 & 25.0 & 38.3 & 92.0 \\
  & Thinking + 100\% solution        & 14.35 & $+13.75$ & 74.4 & 62.8 & 41.1 & 59.4 & 95.2 \\
  & Thinking + 50\% solution         & 16.45 & $+15.85$ & 75.3 & 65.8 & 45.3 & 62.1 & 95.8 \\
  & Thinking + unrelated text        & 16.97 & $+16.37$ & 76.9 & 65.3 & 42.2 & 61.5 & 95.6 \\
  & Thinking + 15\% solution         & 16.74 & $+16.14$ & 75.8 & 67.5 & 45.6 & 63.0 & 96.2 \\
  & Thinking (bare) & 17.06 & $+16.45$ & 78.1 & 70.0 & 45.6 & \textbf{64.5} & 95.6 \\
\bottomrule
\end{tabular}}
\end{table}

\section{Implementation Details and Algorithm}
\label{app:implementation}

\subsection{\method{} Training Algorithm and Numerical Guardrails}
\label{app:algorithm}

Over large vocabularies, near-zero tail probabilities in $\pi_-$ can make the raw log-ratio $s(v \mid x, y_{<t}) \triangleq \log \pi_+(v \mid x, y_{<t}) - \log \pi_-(v \mid x, y_{<t})$ numerically unstable.
Following contrastive decoding \citep{li2023contrastive}, our implementation applies a fixed plausibility mask $\mathcal{V}_{\mathrm{head}}(x, y_{<t}) = \{v \in \mathcal{V} : \pi_+(v \mid x, y_{<t}) \ge \tau \max_{v'} \pi_+(v' \mid x, y_{<t})\}$ with threshold $\tau \in (0, 1)$ and clips the score to $[-M, M]$:
\begin{equation}
  \tilde{s}(v \mid x, y_{<t}) = \operatorname{clip}\!\bigl(s(v \mid x, y_{<t}),\, -M,\, M\bigr) \cdot \mathbb{I}\!\left[v \in \mathcal{V}_{\mathrm{head}}(x, y_{<t})\right],
  \label{eq:guarded_score}
\end{equation}
yielding the guarded static target $\pi_\alpha(v \mid x, y_{<t}) \propto \pi_+(v \mid x, y_{<t})\exp\bigl(\alpha\,\tilde{s}(v \mid x, y_{<t})\bigr)$ used in \cref{eq:epic_loss}.
\cref{alg:epic} summarizes the complete \method{} training loop.
Every gradient step requires only two gradient-free forward passes of the frozen base model $\pi_0$ and one student forward--backward pass over the student's on-policy trajectories, using no ground-truth solutions, verifiers, or KL clipping.

\begin{algorithm}[htbp]
\caption{\method{} training.}
\label{alg:epic}
\begin{algorithmic}[1]
\Require Base model $\pi_0$, prompt set $\mathcal{D}$, contrasting contexts $(c_+, c_-)$, contrast strength $\alpha$.
\State Initialize trainable student $\pi_\theta \gets \pi_0$ and freeze $\pi_0$.
\For{each training step}
  \State Sample prompts $\{x_i\}_{i=1}^B \sim \mathcal{D}$ and on-policy rollouts $y_i \sim \pi_\theta(\cdot \mid x_i)$.
  \State Evaluate $\pi_+(\cdot \mid x_i, y_{i,<t}) = \pi_0(\cdot \mid x_i, y_{i,<t}, c_+)$ and $\pi_-(\cdot \mid x_i, y_{i,<t}) = \pi_0(\cdot \mid x_i, y_{i,<t}, c_-)$.
  \State Form the static contrastive target $\pi_\alpha(\cdot \mid x_i, y_{i,<t})$ via \cref{eq:epic_target} (with guardrails in \cref{eq:guarded_score}).
  \State Update $\theta$ by minimizing the exact forward-KL objective $\mathcal{L}_{\mathrm{EpiC}}(\theta)$ in \cref{eq:epic_loss}.
\EndFor
\State \Return Trained student $\pi_\theta$.
\end{algorithmic}
\end{algorithm}

\subsection{Context Construction, Opening Prefixes, and Template Alignment}
\label{app:prefixes}

\cref{tab:context_instantiation} summarizes the exact context pairs $(c_+, c_-)$ evaluated on the frozen base model $\pi_0$ across all four self-distillation settings.
We follow a minimal-prefix rule: native thinking (\texttt{T}) and non-thinking (\texttt{NT}) templates are used whenever available, and a short fixed assistant opening prefix ($u_+$ or $u_-$) is prepended only on a side lacking a native template, avoiding redundant prefixes that disrupt native reasoning distributions (\cref{app:opt_ablations}).

\begin{table}[htbp]
\centering
\caption{Contrasting contexts evaluated on $\pi_0$ across four self-distillation settings.}
\label{tab:context_instantiation}
\footnotesize
\renewcommand{\arraystretch}{1.06}
\setlength{\tabcolsep}{7pt}
\begin{tabular}{llll}
\toprule
Regime & Student Mode & Deliberative Context $c_+$ & Direct Context $c_-$ \\
\midrule
Cross-Mode (\texttt{T$\to$NT}) & \texttt{NT} & \texttt{T} & \texttt{NT} \\
Strict Non-Thinking (\texttt{NT$\to$NT}) & \texttt{NT} & \texttt{NT} $+\; u_+$ & \texttt{NT} \\
Strict Thinking (\texttt{T$\to$T}) & \texttt{T} & \texttt{T} & \texttt{T} $+\; u_-$ \\
Pure Instruction-Tuned (\texttt{Instruct}) & Standard & Standard $+\; u_+$ & Standard $+\; u_-$ \\
\bottomrule
\end{tabular}
\end{table}

The two fixed assistant opening strings are applied exclusively inside the frozen context during training (never to the trainable student or at inference time):
\begin{itemize}[leftmargin=1.5em,itemsep=0.3em,topsep=0.2em]
  \item \textbf{Reflective prefix $u_+$:}
  \emph{``Okay, let me slow down and think through this carefully instead of rushing to a formula. First, let me read every condition of the problem closely and see what is really going on. Maybe I can try a small example to build intuition, check each step as I go, and reconsider if anything looks off. Hmm. ''}
  \item \textbf{Direct prefix $u_-$:}
  \emph{``I already know how to solve this, so I will just write out one straightforward derivation without pausing to question or recheck my steps. ''}
\end{itemize}
Both strings avoid paragraph breaks and terminate with a trailing sentence-space boundary (\texttt{". "}) so that the student's continuation $y_{1:|y|}$ attaches smoothly after the teacher prefix.

To keep token positions aligned across prompts and teacher contexts, we left-pad all prompts so that every response starts at the same column.
In cross-mode \texttt{T$\to$NT} and strict \texttt{T$\to$T} on hybrid models, the thinking-mode teacher template opens with \texttt{<think>\textbackslash n} before the student continuation so that token $t$ of the student's response aligns with the teacher's next-token prediction; in strict \texttt{NT$\to$NT} and pure \texttt{Instruct}, no thinking tags are inserted on either side.

\subsection{Training and Evaluation Hyperparameters}
\label{app:hyperparams}

\cref{tab:hyperparams} lists the shared training and evaluation hyperparameters across all six models and 14 configurations (run on $8 \times$ NVIDIA H200 GPUs in \texttt{bfloat16} with vLLM rollout generation).
LiveCodeBench v6 (\texttt{test6}, 175 problems from 2025-01 to 2025-04) is graded against the official hidden test cases using \texttt{testing\_util.run\_test}.

\begin{table}[htbp]
\centering
\caption{Shared training and evaluation hyperparameters.}
\label{tab:hyperparams}
\footnotesize
\renewcommand{\arraystretch}{1.06}
\setlength{\tabcolsep}{5pt}
\resizebox{\linewidth}{!}{%
\begin{tabular}{ll|ll}
\toprule
Training Parameter & Value & Evaluation Parameter & Value \\
\midrule
Prompt dataset         & OpenThoughts-Math-30K (prompts only) & Decoding engine        & vLLM (\texttt{bfloat16}) \\
LoRA rank / alpha      & $r = 64$, $\alpha_{\mathrm{LoRA}} = 128$ (all linear) & Decoding sampling & $T = 1.0$, $p = 0.95$ \\
Optimizer / schedule   & AdamW, lr $5\times 10^{-6}$, linear decay & Max generation length & 38,912 tokens \\
Batch size / steps     & Effective batch 32, fixed 300 steps & Competition math $k$   & $\mathrm{avg@12}$ (5 benchmarks) \\
Grad clipping / dtype  & Max norm $0.1$, \texttt{bfloat16}   & MATH-500 / OOD $k$     & $\mathrm{avg@4}$ (SciBench, LogiQA, LCB v6) \\
Rollout sampling       & $T = 1.1, p = 0.95, k = 20$, max 1,024 tok & Statistical testing    & Paired bootstrap ($B = 2{,}000$, 95\% CI) \\
\method{} defaults     & $\alpha = 2.0$, $\tau = 0.01$, $M = 3.0$, clip $= 0$ & Hardware              & $8 \times$ NVIDIA H200 \\
\bottomrule
\end{tabular}}
\end{table}

\clearpage
\section{Supplementary Ablations and Extended Results}
\label{app:extra_exp}

\subsection{Divergence, Minimal-Prefix, and Multi-Seed Ablations}
\label{app:opt_ablations}

\cref{tab:opt_ablations} summarizes three supplementary ablations at step 300 (AIME24, AIME25, HMMT25, $\mathrm{avg@12}$ \%): (i) mode-covering forward KL outperforms reverse KL and Jensen--Shannon divergence on Qwen3-4B (\texttt{NT$\to$NT}), though all three substantially beat the base model ($18.2\%$); (ii) stacking redundant prefixes onto native thinking/non-thinking templates lowers accuracy in both \texttt{T$\to$NT} and \texttt{T$\to$T}, supporting the minimal-prefix rule in \cref{tab:context_instantiation}; and (iii) \method{} exhibits low variance across three random seeds (42--44), with the default seed-42 run ($55.9\%$ on Qwen3-4B \texttt{NT$\to$NT}) slightly below the three-seed mean ($56.3\%$).

\begin{table}[htbp]
\centering
\caption{Divergence, minimal-prefix, and multi-seed ablations.}
\label{tab:opt_ablations}
\footnotesize
\renewcommand{\arraystretch}{1.06}
\begin{subtable}[t]{0.50\linewidth}
\centering
\caption{Divergence and prefix ablations (Qwen3-4B).}
\setlength{\tabcolsep}{4pt}
\resizebox{\linewidth}{!}{%
\begin{tabular}{llr}
\toprule
Setting & Variant & Comp.\ Avg. \\
\midrule
\multirow{3}{*}{\texttt{NT$\to$NT}}
  & Reverse KL (RKL) & 54.4 \\
  & Jensen--Shannon (JSD) & 54.1 \\
  & \cellcolor{atrialight}\textbf{Forward KL (\method{})} & \cellcolor{atrialight}\textbf{55.9} \\
\midrule
\multirow{2}{*}{\texttt{T$\to$NT}}
  & Redundant prefixes (\texttt{T+$u_+$}, \texttt{NT+$u_-$}) & 62.8 \\
  & \cellcolor{atrialight}\textbf{\method{}} (bare \texttt{T}, bare \texttt{NT}) & \cellcolor{atrialight}\textbf{65.2} \\
\midrule
\multirow{2}{*}{\texttt{T$\to$T}}
  & Redundant prefixes (\texttt{T+$u_+$}, \texttt{T+$u_-$}) & 61.5 \\
  & \cellcolor{atrialight}\textbf{\method{}} (bare \texttt{T}, \texttt{T+$u_-$}) & \cellcolor{atrialight}\textbf{63.2} \\
\bottomrule
\end{tabular}}
\end{subtable}%
\hfill
\begin{subtable}[t]{0.47\linewidth}
\centering
\caption{Three-seed reproducibility.}
\setlength{\tabcolsep}{3.5pt}
\resizebox{\linewidth}{!}{%
\begin{tabular}{lrrrr}
\toprule
Configuration & s42 & s43 & s44 & Mean $\pm$ SD \\
\midrule
Qwen3-1.7B (\texttt{T$\to$NT}) & 41.3 & 41.6 & 40.4 & $41.1 \pm 0.6$ \\
Qwen3-4B (\texttt{NT$\to$NT})  & 55.9 & 55.2 & 57.9 & $56.3 \pm 1.4$ \\
\bottomrule
\end{tabular}}
\end{subtable}
\end{table}

\subsection{Same-Protocol Comparison Against Purified OPSD}
\label{app:same_protocol}

\cref{tab:same_protocol} compares \method{} against Purified OPSD \citep{shen2026purified} in strict \texttt{T$\to$T} under the shared 300-step protocol (\cref{app:hyperparams}; $\mathrm{avg@12}$ \% over AIME24, AIME25, and HMMT25).
Without ground-truth solutions, \method{} outperforms Purified OPSD on both Qwen3-1.7B and Qwen3-4B.

\begin{table}[htbp]
\centering
\caption{Same-protocol comparison against Purified OPSD in strict thinking mode (\texttt{T$\to$T}).}
\label{tab:same_protocol}
\footnotesize
\renewcommand{\arraystretch}{1.06}
\setlength{\tabcolsep}{5.5pt}
\begin{tabular}{llrrrrr}
\toprule
Model & Method & GT Sol. & AIME24 & AIME25 & HMMT25 & Comp.\ Avg. \\
\midrule
\multirow{3}{*}{Qwen3-1.7B}
  & Base (\texttt{T})    & ---        & 48.1 & 39.2 & 25.0 & 37.4 \\
  & Purified OPSD        & \checkmark & \textbf{53.6} & 34.7 & 25.0 & 37.8 \\
  & \cellcolor{atrialight}\textbf{\method{}} & \cellcolor{atrialight}$\times$ & \cellcolor{atrialight}51.9 & \cellcolor{atrialight}\textbf{41.4} & \cellcolor{atrialight}\textbf{26.9} & \cellcolor{atrialight}\textbf{40.1} \\
\midrule
\multirow{3}{*}{Qwen3-4B}
  & Base (\texttt{T})    & ---        & 74.7 & 66.7 & 42.8 & 61.4 \\
  & Purified OPSD        & \checkmark & 72.8 & 62.8 & 42.5 & 59.4 \\
  & \cellcolor{atrialight}\textbf{\method{}} & \cellcolor{atrialight}$\times$ & \cellcolor{atrialight}\textbf{75.3} & \cellcolor{atrialight}\textbf{67.5} & \cellcolor{atrialight}\textbf{46.7} & \cellcolor{atrialight}\textbf{63.2} \\
\bottomrule
\end{tabular}
\end{table}

\subsection{MATH-500, Response Statistics, and Confidence Intervals}
\label{app:bootstrap}

\cref{tab:full_ci} reports MATH-500 ($\mathrm{avg@4}$, \%), mean competition response length in thousands of tokens (matched-mode Base $\to$ \method{}) and \method{} truncation rate (\%), and problem-level paired bootstrap 95\% confidence intervals ($B = 2{,}000$) relative to each matched-mode base model.
Comp.\ $\Delta$ averages AIME24, AIME25, and HMMT25 (90 problems); Sci+Logi $\Delta$ covers SciBench and LogiQA 2.0 (400 problems); asterisks ($^*$) denote 95\% CIs strictly above zero.
In cross-mode \texttt{T$\to$NT}, every hybrid model also surpasses its native \texttt{Base (T)} baseline with a positive 95\% CI ($+3.9\;[+0.9, +6.9]$ on Qwen3-1.7B, $+3.8\;[+1.8, +5.9]$ on Qwen3-4B, $+3.7\;[+1.5, +6.2]$ on Qwen3-8B, and $+5.7\;[+2.1, +9.4]$ on SmolLM3-3B); pooling all four hybrid models in \texttt{T$\to$T} (360 problems) yields a significant gain of $+2.34\;[+1.13, +3.59]$ points.
Compute-matched $\mathrm{maj@}k$ test-time scaling curves controlling for total generated tokens are presented in \cref{sec:exp_tts} (\cref{fig:majk_scaling}).

\begin{table}[htbp]
\centering
\caption{MATH-500 results, competition response statistics, and paired bootstrap 95\% confidence intervals.}
\label{tab:full_ci}
\footnotesize
\setlength{\aboverulesep}{0.28ex}
\setlength{\belowrulesep}{0.40ex}
\renewcommand{\arraystretch}{1.00}
\setlength{\tabcolsep}{3.5pt}
\begin{tabular}{@{}ll@{\hspace{7pt}}r@{\hspace{9pt}}r@{$\,\to\,$}rr@{\hspace{9pt}}r@{$\;$}l@{\hspace{7pt}}r@{$\;$}l@{}}
\toprule
& & & \multicolumn{3}{c@{\hspace{9pt}}}{Competition Response} & \multicolumn{4}{c@{}}{Paired Bootstrap 95\% CI} \\
\cmidrule(r{9pt}){4-6} \cmidrule(){7-10}
Model & Setting & MATH-500 & \multicolumn{2}{c}{Len.\ (k)} & \multicolumn{1}{r@{\hspace{9pt}}}{Trunc.\ (\%)} & \multicolumn{2}{c@{\hspace{7pt}}}{Comp.\ $\Delta$} & \multicolumn{2}{c@{}}{Sci+Logi $\Delta$} \\
\midrule
\multirow{3}{*}{Qwen3-1.7B}
  & \texttt{T$\to$NT}  & 91.9 &  2.5 & 23.8 &  7.8 & $+32.5$ & $[+25.7, +39.8]^*$ & $+17.8$ & $[+14.4, +21.4]^*$ \\
  & \texttt{NT$\to$NT} & 89.0 &  2.5 & 19.1 &  6.5 & $+22.9$ & $[+17.2, +29.2]^*$ & $+11.1$ & $[+8.2, +14.0]^*$  \\
  & \texttt{T$\to$T}   & 91.1 & 18.2 & 25.8 & 17.8 & $+2.7$  & $[+0.2, +5.4]^*$   & $+1.8$  & $[-0.3, +3.8]$     \\
\midrule
\multirow{3}{*}{Qwen3-4B}
  & \texttt{T$\to$NT}  & 95.1 &  3.0 & 21.3 &  8.7 & $+47.0$ & $[+39.4, +54.7]^*$ & $+12.1$ & $[+9.1, +15.1]^*$  \\
  & \texttt{NT$\to$NT} & 95.2 &  3.0 & 17.7 &  2.6 & $+37.8$ & $[+30.9, +44.6]^*$ & $+9.8$  & $[+6.9, +12.8]^*$  \\
  & \texttt{T$\to$T}   & 95.6 & 17.2 & 22.1 & 10.5 & $+1.8$  & $[-0.3, +3.7]$     & $+1.0$  & $[-0.4, +2.4]$     \\
\midrule
\multirow{3}{*}{Qwen3-8B}
  & \texttt{T$\to$NT}  & 95.9 &  3.0 & 21.6 & 10.7 & $+46.9$ & $[+39.1, +54.4]^*$ & $+14.3$ & $[+11.4, +17.3]^*$ \\
  & \texttt{NT$\to$NT} & 95.8 &  3.0 & 19.9 &  6.7 & $+40.8$ & $[+33.4, +48.1]^*$ & $+12.4$ & $[+9.5, +15.6]^*$  \\
  & \texttt{T$\to$T}   & 96.2 & 17.9 & 22.2 & 10.6 & $+1.8$  & $[-0.6, +4.1]$     & $+1.1$  & $[-0.3, +2.5]$     \\
\midrule
\multirow{3}{*}{SmolLM3-3B}
  & \texttt{T$\to$NT}  & 90.5 &  1.0 & 20.5 &  4.1 & $+35.3$ & $[+28.2, +42.1]^*$ & $+13.3$ & $[+9.8, +16.7]^*$  \\
  & \texttt{NT$\to$NT} & 82.7 &  1.0 & 15.2 &  1.1 & $+21.2$ & $[+15.7, +27.2]^*$ & $+9.4$  & $[+5.8, +13.1]^*$  \\
  & \texttt{T$\to$T}   & 92.5 & 15.3 & 18.3 &  1.1 & $+3.2$  & $[+0.6, +6.1]^*$   & $+3.3$  & $[+0.8, +5.9]^*$   \\
\midrule
Qwen3-4B-Inst  & \texttt{Instruct} & 95.5 & 10.4 & 12.8 & 5.3 & $+9.5$ & $[+5.7, +13.7]^*$ & $+2.3$ & $[+0.4, +4.2]^*$ \\
\midrule
Olmo-3-7B-Inst & \texttt{Instruct} & 94.0 &  7.5 & 15.1 & 0.1 & $+7.7$ & $[+4.2, +11.4]^*$ & $+6.7$ & $[+3.8, +9.5]^*$ \\
\bottomrule
\end{tabular}
\end{table}

\subsection{Detailed LiveCodeBench v6 Breakdown}
\label{app:lcb}

\cref{tab:lcb_detail} reports the difficulty breakdown on LiveCodeBench v6 (\texttt{test6}, 175 problems, $\mathrm{avg@4}$, \%) with paired bootstrap 95\% CIs ($B = 2{,}000$; $^*$ strictly above zero).
\method{} improves $\mathrm{pass@1}$ in all 14 configurations (12/14 significant), with the largest relative lifts on Medium and Hard problems.

\begin{table}[htbp]
\centering
\caption{LiveCodeBench v6 results.}
\label{tab:lcb_detail}
\footnotesize
\setlength{\aboverulesep}{0.28ex}
\setlength{\belowrulesep}{0.40ex}
\renewcommand{\arraystretch}{1.00}
\setlength{\tabcolsep}{4.5pt}
\begin{tabular}{llrrrrrl}
\toprule
Model & Method & $\mathrm{pass@1}$ & $\mathrm{pass@4}$ & Easy & Medium & Hard & $\Delta\;\mathrm{pass@1}$ [95\% CI] \\
\midrule
\multirow{5}{*}{Qwen3-1.7B}
  & Base (\texttt{NT})             & 14.9 & 18.3 & 53.5 &  4.8 &  0.6 & --- \\
  & Base (\texttt{T})              & 30.1 & 37.7 & 85.5 & 26.0 &  3.1 & --- \\
  \cmidrule(lr){2-8}
  & \method{} (\texttt{T$\to$NT})  & 17.7 & 26.3 & 58.7 & 10.1 &  0.6 & $+2.9\;[+0.4, +5.4]^*$ \\
  & \method{} (\texttt{NT$\to$NT}) & 19.0 & 28.6 & 63.4 & 11.5 &  0.0 & $+4.1\;[+1.9, +6.7]^*$ \\
  & \method{} (\texttt{T$\to$T})   & \textbf{33.3} & \textbf{40.0} & \textbf{87.2} & \textbf{30.3} & \textbf{6.3} & $+3.1\;[+1.1, +5.3]^*$ \\
\midrule
\multirow{5}{*}{Qwen3-4B}
  & Base (\texttt{NT})             & 26.0 & 32.6 & 80.2 & 16.3 &  3.1 & --- \\
  & Base (\texttt{T})              & 48.7 & 57.7 & \textbf{96.5} & 55.8 & 18.4 & --- \\
  \cmidrule(lr){2-8}
  & \method{} (\texttt{T$\to$NT})  & 29.9 & 39.4 & 83.1 & 22.1 &  6.3 & $+3.9\;[+0.4, +7.3]^*$ \\
  & \method{} (\texttt{NT$\to$NT}) & 38.4 & 49.7 & 85.5 & 37.5 & 13.8 & $+12.4\;[+8.4, +16.9]^*$ \\
  & \method{} (\texttt{T$\to$T})   & \textbf{52.0} & \textbf{58.9} & 95.3 & \textbf{60.1} & \textbf{23.4} & $+3.3\;[+0.9, +5.7]^*$ \\
\midrule
\multirow{5}{*}{Qwen3-8B}
  & Base (\texttt{NT})             & 25.7 & 31.4 & 81.4 & 16.3 &  1.9 & --- \\
  & Base (\texttt{T})              & 50.6 & \textbf{61.1} & \textbf{97.1} & 57.7 & 20.9 & --- \\
  \cmidrule(lr){2-8}
  & \method{} (\texttt{T$\to$NT})  & 27.3 & 36.0 & 77.3 & 25.5 &  1.6 & $+1.6\;[-1.3, +4.4]$ \\
  & \method{} (\texttt{NT$\to$NT}) & 38.9 & 52.6 & 86.6 & 42.3 & 10.9 & $+13.1\;[+9.0, +17.4]^*$ \\
  & \method{} (\texttt{T$\to$T})   & \textbf{52.1} & 60.6 & \textbf{97.1} & \textbf{61.5} & \textbf{21.9} & $+1.6\;[-0.7, +4.0]$ \\
\midrule
\multirow{5}{*}{SmolLM3-3B}
  & Base (\texttt{NT})             & 17.4 & 26.9 & 58.7 &  9.6 &  0.3 & --- \\
  & Base (\texttt{T})              & 32.3 & 44.0 & 86.6 & 28.4 &  5.6 & --- \\
  \cmidrule(lr){2-8}
  & \method{} (\texttt{T$\to$NT})  & 21.3 & 34.3 & 64.5 & 13.0 &  3.4 & $+3.9\;[+1.3, +6.6]^*$ \\
  & \method{} (\texttt{NT$\to$NT}) & 26.3 & 37.7 & 73.3 & 24.0 &  2.5 & $+8.9\;[+5.6, +12.3]^*$ \\
  & \method{} (\texttt{T$\to$T})   & \textbf{35.9} & \textbf{45.1} & \textbf{89.0} & \textbf{34.6} & \textbf{8.1} & $+3.6\;[+1.4, +5.9]^*$ \\
\midrule
\multirow{2}{*}{Qwen3-4B-Inst}
  & Base (\texttt{Instruct})       & 33.6 & 40.0 & 86.0 & 30.8 &  7.2 & --- \\
  & \method{} (\texttt{Instruct})  & \textbf{37.7} & \textbf{48.6} & \textbf{87.8} & \textbf{38.9} & \textbf{10.0} & $+4.1\;[+1.6, +6.9]^*$ \\
\midrule
\multirow{2}{*}{Olmo-3-7B-Inst}
  & Base (\texttt{Instruct})       & 24.3 & 36.6 & 74.4 & 13.5 &  4.4 & --- \\
  & \method{} (\texttt{Instruct})  & \textbf{27.9} & \textbf{40.6} & \textbf{76.2} & \textbf{21.6} & \textbf{5.9} & $+3.6\;[+0.9, +6.1]^*$ \\
\bottomrule
\end{tabular}
\end{table}